\pdfoutput=1
\documentclass[10pt,a4paper]{article}
\usepackage[hmargin=2cm,vmargin=2.2cm]{geometry}
\usepackage[T1]{fontenc}
\usepackage{lmodern}
\usepackage{xcolor}

\usepackage[numbers,sort&compress]{natbib}
\usepackage{amsmath}
\usepackage{amssymb}
\usepackage{graphicx}
\usepackage{tabularx}
\usepackage{array}
\usepackage{multirow}
\usepackage{algorithm}
\usepackage{algpseudocode}
\usepackage{url}
\newcolumntype{Y}{>{\raggedright\arraybackslash}X}
\newcolumntype{L}[1]{>{\raggedright\arraybackslash}p{#1}}
\usepackage{xurl}
\usepackage[colorlinks=true,allcolors=blue]{hyperref}

\newcommand{\nRescEN}{37}
\newcommand{\nFailEN}{4}
\newcommand{\fixStdMax}{0.08}
\newcommand{\fixDefMax}{10.9}
\newcommand{\fixDefMedAbs}{0.82}
\newcommand{\fixNinv}{37}

\newcommand{\fixCost}{0.37}
\newcommand{\fixN}{37}
\newcommand{\fixNbelow}{30}
\newcommand{\fixCostLo}{-1.10}
\newcommand{\fixCostHi}{0.99}
\newcommand{\fixVsUnit}{1.53}
\newcommand{\fixTauNU}{0.889}
\newcommand{\fixTauSU}{0.904}
\newcommand{\fixTauSN}{0.967}
\newcommand{\nRescPL}{30}
\newcommand{\plPop}{152}
\newcommand{\plTau}{0.928}
\newcommand{\plSwaps}{411}
\newcommand{\plPairs}{11{,}476}
\newcommand{\plRobust}{315}
\newcommand{\plOwn}{30}
\newcommand{\plPassed}{89}
\newcommand{\plMaxMove}{44}
\newcommand{\plDown}{24}
\newcommand{\plUp}{6}
\newcommand{\plRepro}{76}

\newcommand{\plMedChange}{-2.97}
\newcommand{\plDirectTau}{0.890}
\newcommand{\plDirectSwaps}{633}
\newcommand{\cvN}{8}
\newcommand{\cvInvMax}{7.7}
\newcommand{\cvInvMed}{0.27}
\newcommand{\cvMed}{-0.19}
\newcommand{\cvLo}{-8.1}
\newcommand{\cvHi}{1.6}
\newcommand{\plOverlap}{29}
\newcommand{\plUnitLike}{2}
\newcommand{\plxN}{20}
\newcommand{\plxTau}{0.945}
\newcommand{\plxSwaps}{317}
\newcommand{\plxRobust}{245}
\newcommand{\plxMax}{45}
\newcommand{\plOwnHalf}{27}
\newcommand{\cvToxMax}{7.7}

\newcommand{\cvBankMax}{0.29}
\newcommand{\enAnyOff}{7}

\newcommand{\plAnyOff}{10}
\newcommand{\plAllOff}{3}
\newcommand{\taTopTwentyUn}{2}

\newcommand{\taTopTwentyApi}{4}

\newcommand{\taTopSeventysevenUn}{18}
\newcommand{\taTopSeventysevenBig}{10}
\newcommand{\taTopSeventysevenFail}{4}
\newcommand{\taTopSeventysevenCode}{4}
\newcommand{\taTopSeventysevenApi}{10}
\newcommand{\taTopSeventysevenUnk}{13}
\newcommand{\rhoAll}{0.35}
\newcommand{\rhoAllP}{0.03}
\newcommand{\rhoNS}{-0.05}
\newcommand{\rhoNSP}{0.78}
\newcommand{\nNS}{31}

\newcommand{\plBand}{present}
\newcommand{\plReproRule}{falls below}
\newcommand{\fixPTBanking}{$-0.26$}
\newcommand{\fixPTnBanking}{31/37}
\newcommand{\fixPTMTOPDomain}{$-0.10$}
\newcommand{\fixPTnMTOPDomain}{29/37}
\newcommand{\fixPTMassiveIntent}{$-0.59$}
\newcommand{\fixPTnMassiveIntent}{31/37}
\newcommand{\fixPTMassiveScenario}{$-0.49$}
\newcommand{\fixPTnMassiveScenario}{30/37}
\newcommand{\fixPTToxicConversations}{$-0.39$}
\newcommand{\fixPTnToxicConversations}{32/37}
\newcommand{\fixPTTweetSentimentExtraction}{$-0.69$}
\newcommand{\fixPTnTweetSentimentExtraction}{31/37}
\newcommand{\fixPTAmazonCounterfactual}{$-0.28$}
\newcommand{\fixPTnAmazonCounterfactual}{27/37}
\newcommand{\altN}{115}
\newcommand{\altRes}{37}
\newcommand{\altNorm}{78}
\newcommand{\altPairs}{6{,}555}
\newcommand{\altNormRepro}{82}
\newcommand{\altNormReproBank}{63}

\newcommand{\altNormShiftTask}{0.39}
\newcommand{\altNormShiftMean}{0.07}
\newcommand{\altTauTenth}{0.564}
\newcommand{\altSwapTenth}{1{,}429}
\newcommand{\altDownTenth}{13}
\newcommand{\altUpTenth}{24}
\newcommand{\altMaxTenth}{90}
\newcommand{\altSameTenth}{21}
\newcommand{\altMedResTenth}{5.07}
\newcommand{\altLossQTenth}{10.0}
\newcommand{\altLossMaxTenth}{29.9}
\newcommand{\altMedNormTenth}{2.87}
\newcommand{\altTauUnit}{0.891}
\newcommand{\altSwapUnit}{357}
\newcommand{\altDownUnit}{29}
\newcommand{\altUpUnit}{8}
\newcommand{\altMaxUnit}{28}

\newcommand{\altTauTen}{0.848}
\newcommand{\altSwapTen}{499}
\newcommand{\altDownTen}{32}
\newcommand{\altUpTen}{4}
\newcommand{\altMaxTen}{43}
\newcommand{\altSameTen}{33}

\begin{document}
\renewcommand{\topfraction}{0.9}
\renewcommand{\bottomfraction}{0.8}
\renewcommand{\textfraction}{0.07}
\renewcommand{\floatpagefraction}{0.75}
\renewcommand{\dbltopfraction}{0.9}
\renewcommand{\dblfloatpagefraction}{0.85}
\setcounter{topnumber}{3}
\setcounter{bottomnumber}{2}
\setcounter{totalnumber}{5}
\setcounter{dbltopnumber}{3}
\setlength{\emergencystretch}{2em}
\title{Vector length shifts MTEB classification rankings under a fixed-penalty probe}
\author{Miit Daga\thanks{ORCID: 0009-0005-4629-458X. Email: \href{mailto:miit.daga2022@vitalum.ac.in}{miit.daga2022@vitalum.ac.in}}
\qquad Swarna Priya Ramu\thanks{Corresponding author. ORCID: 0000-0002-8287-9690. Email: \href{mailto:swarnapriya.rm@vit.ac.in}{swarnapriya.rm@vit.ac.in}}\\[6pt]
\normalsize School of Computer Science Engineering and Information Systems,\\
\normalsize Vellore Institute of Technology, Vellore 632014, Tamil Nadu, India}
\date{}
\maketitle

\begin{abstract}
Neural text-embedding models are often compared by freezing them and training a simple classifier on the vectors they return. This study shows that the comparison depends on vector length, which cosine similarity ignores. In the Massive Text Embedding Benchmark (MTEB), a widely used leaderboard, the classifier is a logistic regression with a fixed penalty, fitted to a few labelled examples per class. By a standard property of $\ell_2$-penalised learning, rescaling every vector by $c$ is equivalent to dividing the penalty by $c^{2}$, so short vectors are scored under stronger regularisation than long ones; to our knowledge, the effect on MTEB rankings had not been measured. Thirty-seven models that do not normalise their output were re-scored on seven English classification tasks through the benchmark's own pipeline with one change, each vector divided by its length. Of the 32{,}131 model pairs in the ranking of 254 models, 710 swap order, and 30 of the 37 models fall, by up to 57 places. None of the 37 ranks near the top of the leaderboard. For several larger, higher-ranked models, checked in an exploratory extension, the official scores match raw vectors on some tasks and unit-length vectors on others. Within a 115-model subset, 16 of the 37 rank changes reverse at one tenth of unit length. Standardising features first removes the dependence on scale, with scores a median \fixCost{} accuracy points lower. Anyone ranking frozen networks with a fixed-penalty classifier should first check whether each one normalises its output.
\end{abstract}


\section{Introduction}\label{sec:intro}
\begin{figure}[!htbp]
\centering
\includegraphics[width=0.6\textwidth]{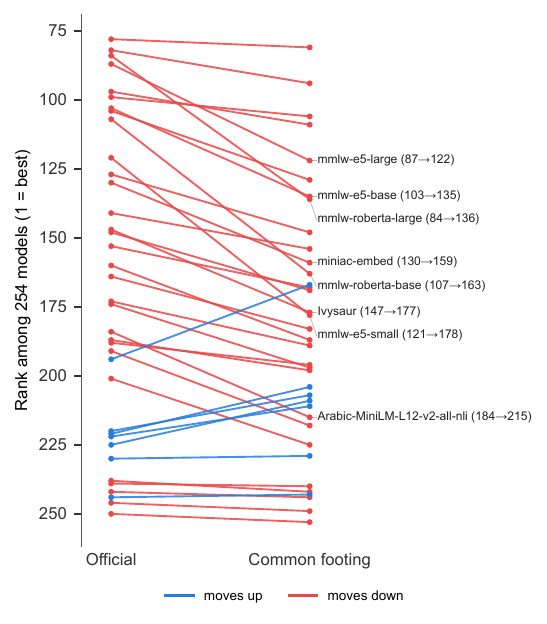}
\caption{Vector length alone reorders the classification ranking: at unit length, 30 of the 37 re-scored models fall, by up to 57 places. Rank of each re-scored model among 254 models on the official leaderboard (left) and after each of its vectors is divided by its length (right; the common footing). Blue: model moves up; red: model moves down. Labels give the eight largest moves.}
\label{fig:rankslope}
\end{figure}

Most text-embedding models are neural networks that learn vector representations of documents, and one common test of such a network is to freeze it and train a simpler learner on the vectors it returns. A practitioner choosing a model usually starts from a benchmark of this kind, the Massive Text Embedding Benchmark (MTEB) leaderboard \citep{muennighoff2023mteb,enevoldsen2025mmteb}. The benchmark scores each model on dozens of retrieval, clustering, classification and similarity tasks with a fixed protocol and ranks the models by their averages, so a position on the leaderboard reads as a statement about the model. For the classification tasks that statement rests on a small piece of machinery: the benchmark freezes the model, encodes a few labelled examples per class, and fits a logistic regression with a fixed $\ell_2$ penalty on the raw vectors \citep{pedregosa2011scikit}. This linear classifier on frozen vectors is called a probe, and its test accuracy is the model's classification score. Vector length alone reorders the resulting ranking: when 37 models that do not normalise their output are re-scored with every vector at unit length, 30 of them fall, by up to 57 places (Figure~\ref{fig:rankslope}).

A frozen network and the probe trained on it form one learning system, and the length of the network's output sets how strongly that system is regularised. A logistic regression with a fixed penalty responds to the length of its inputs: multiplying every vector by a constant $c$ is equivalent to multiplying the inverse penalty strength by $c^{2}$, so longer vectors receive a weaker effective penalty and shorter ones a stronger penalty (Section~\ref{sec:background:scaling}). Cosine similarity, which most embedding models are trained and used with, ignores this length entirely. Released models differ on exactly this point. Some normalise their outputs to unit length; others return whatever length their architecture and pooling produce, and among the models re-scored here the mean length ranges from 2.6 to 165. Of the 254 models with official scores on every English classification task, the audit in Section~\ref{sec:setup:audit} classifies 58 as unnormalised from their configuration and 7 more as probably unnormalised, two of which turned out to return unit-length vectors when measured; 62 closed or unreadable models could not be audited. For these models the classification score mixes two things: how well their embeddings separate the classes, and where their output length happens to place them on the probe's regularisation path. Retrieval and similarity scores computed with cosine similarity are not affected. Linear probes on frozen features are also used to score representations in computer vision \citep{kolesnikov2019revisiting}, and the scaling identity holds for any probe that applies a fixed $\ell_2$ penalty to raw features; only MTEB is measured here.

This paper measures how large that second component is and how it changes the classification ranking. Each of \nRescEN{} unnormalised English models was re-scored through the benchmark's own evaluation code with one change, its vectors divided by their length, and the result compared with the official scores of all 254 models on the mean of the seven classification tasks other than IMDb. Placing every model's vectors at unit length gives what the paper calls the common footing; it is the length at which the benchmark scores normalised models, and other common lengths give other rankings (Section~\ref{sec:results:ranking}). Because some official scores come from older benchmark releases, each re-scored model's official score is shifted by its measured change (the delta correction) rather than replaced. Re-scoring reproduces 90\% of the official task scores to within half a point. The effect on individual scores is large and its sign depends on the task: Banking77 accuracy falls for all 37 models at unit length, while TweetSentimentExtraction accuracy rises for 35. In the classification ranking, Kendall's $\tau_b$ is 0.956 and 710 model pairs swap order. Six of the seven re-scored models that move up are static word-embedding models; none of the re-scored models ranks in the official top 77. Ten larger models, several of them in the official top 40, were run as an exploratory extension (Section~\ref{sec:results:large}). The official scores of at least four of them match raw vectors on some tasks and unit-length vectors on others, and another, GeoEmbedding, would rank 39th instead of 25th if its scores were computed from the raw vectors that the current release returns. A second script by the same authors, which does not call the benchmark's evaluation code, reproduces $\tau_b$ and the swaps exactly.

Standardising each feature on the training draw before fitting makes the probe invariant to any global rescaling, because the standardised features are the same at every scale; multiplying the vectors by ten changes its scores by at most \fixStdMax{} points, against up to \fixDefMax{} points for the official probe. It leaves differences in per-text length in place, and its effect on the full ranking is not measured here. The same analysis on the seven Polish classification tasks of MTEB(pol, v1) \citep{poswiata2026plmteb}, with \nRescPL{} models re-scored, gives $\tau_b = \plTau$; most of these models were also re-scored in English, and only \plRepro\% of the Polish task scores reproduce within half a point, below the 80\% the plan required, so the Polish result supports the English one without replicating it on new models.

The study makes four contributions:
\begin{itemize}
\item a measurement of how re-scoring 37 models at unit length changes the 254-model classification ranking, with a resampling check of the swapped pairs, a second implementation, the same analysis on a Polish task suite, and a check of the direction of rank changes at two other common lengths, and an exploratory test of whether the official scores of ten larger models match raw or unit-length vectors;
\item a normalisation audit of the 254 English and 152 Polish models with full official classification scores, separating models that return unit-length vectors from those that do not;
\item a re-scoring procedure that runs the benchmark's own pipeline on cached embeddings and isolates vector length as the only changed factor;
\item a measurement of the cost of a scale-invariant variant of the probe, with standardised features, under the few-shot protocol.
\end{itemize}

Section~\ref{sec:related} reviews related work and Section~\ref{sec:background} sets out the probe and the scaling argument. Section~\ref{sec:method} describes the re-scoring framework and Section~\ref{sec:setup} the populations, the audit and the statistics. Section~\ref{sec:results} reports the results and discusses them, and Section~\ref{sec:conclusion} closes with limitations and future work.

\section{Related Work}\label{sec:related}
Four lines of work bear on the question: the design of text-embedding benchmarks, linear probing as an evaluation protocol, the geometry of embedding spaces, and the robustness of leaderboards to evaluation choices. Table~\ref{tab:comparison} positions the closest studies against this one.

\begin{table}[!htbp]
\centering
\caption{Prior work most comparable to this study: setting, key finding, what is evaluated, and the specific gap this study addresses relative to that work. The final row summarises this study.}
\label{tab:comparison}
\footnotesize
\begin{tabularx}{\textwidth}{|p{1.9cm}|p{1.85cm}|X|p{2.05cm}|X|}
\hline
\textbf{Work} & \textbf{Setting} & \textbf{Key finding} & \textbf{Evaluation} & \textbf{Gap addressed here} \\
\hline
\citet{muennighoff2023mteb} & Text embeddings, 8 task types & Introduces MTEB; classification scored by a logistic-regression probe on frozen embeddings & Benchmark design & The probe's sensitivity to vector length is not examined \\
\hline
\citet{enevoldsen2025mmteb} & Multilingual embeddings, 500+ tasks & Extends the benchmark to many languages and cuts evaluation cost & Benchmark design & Keeps the same probe; scale dependence is not tested \\
\hline
\citet{conneau2018senteval} & Sentence embeddings & Tunes the probe's $\ell_2$ penalty by cross-validation & Protocol design & Does not examine how tuning changes rankings, or how it behaves with 8 to 32 examples per class \\
\hline
\citet{kolesnikov2019revisiting} & Self-supervised vision models & Linear-evaluation results change with architecture and evaluation details & Benchmark critique & Concerns training of the probe in vision; not the fixed-penalty, few-shot probe of MTEB \\
\hline
\citet{hewitt2019designing} & Linguistic probes & Probe capacity and regularisation change what a probe appears to reveal & Probe methodology & Studies what probes measure, not how a fixed probe ranks models \\
\hline
\citet{ethayarajh2019contextual} & Contextual word embeddings & Representations occupy a narrow cone (anisotropy) & Embedding geometry & Analyses geometry for similarity, not its effect on a benchmark probe \\
\hline
\citet{alzahrani2024benchmarks} & LLM leaderboards & Small changes to evaluation format reorder models & Leaderboard robustness & Concerns prompt and answer format in generative evaluation, not embedding probes \\
\hline
\citet{rastogi2026reliability} & MTEB, 17 languages & Aggregated scores hide coverage gaps and language-specific rank inversions & Leaderboard audit & Takes task scores as given; does not question how a task score is computed \\
\hline
\textbf{This work} & \textbf{MTEB classification, English and Polish} & \textbf{Rescaling embeddings, which leaves cosine similarity unchanged, changes classification scores and the classification ranking; a standardised probe is invariant to global scale} & \textbf{Controlled re-scoring through the benchmark's own pipeline} & \textbf{Measures the effect on scores and ranks, and the cost of a scale-invariant probe} \\
\hline
\end{tabularx}
\end{table}

\subsection{Text-embedding benchmarks}\label{sec:related:benchmarks}
MTEB brought retrieval, clustering, classification, semantic similarity and several other task types under one leaderboard \citep{muennighoff2023mteb}, and MMTEB extended it to hundreds of tasks across many languages while reducing evaluation cost \citep{enevoldsen2025mmteb}. Language-specific suites built on the same code, among them PL-MTEB for Polish \citep{poswiata2026plmteb} and ruMTEB for Russian \citep{snegirev2025rumteb}, inherit its classification protocol. The maintainers have since documented how they keep results reproducible across releases \citep{chung2025maintaining}. Recent audits of the leaderboard look at how task scores are aggregated: \citet{rastogi2026reliability} reports rank inversions across languages and coverage asymmetries in the aggregate. None of these studies asks whether the task score itself depends on a property of the embedding that carries no task information, which is the question here.

\subsection{Linear probing as an evaluation protocol}\label{sec:related:probing}
A linear classifier trained on frozen features is the standard way to score a representation without fine-tuning it. SentEval tunes the probe's $\ell_2$ penalty by cross-validation on each task \citep{conneau2018senteval}, and linear probes of self-supervised vision models often normalise features first, for instance with a batch normalisation without affine parameters before the linear classifier \citep{he2022masked}. In computer vision, \citet{kolesnikov2019revisiting} found that conclusions drawn from linear evaluation of self-supervised models change with the network architecture and the details of probe training. Work on linguistic probes showed that a probe's capacity and regularisation shape what it appears to detect \citep{hewitt2019designing}. These studies treat the probe as a measuring instrument whose settings matter; they do not examine the case MTEB sits in, a probe with a fixed penalty applied to models whose outputs differ in length by an order of magnitude, trained on a handful of examples per class.

\subsection{Geometry of embedding spaces}\label{sec:related:geometry}
Contextual embeddings are anisotropic: they concentrate in a narrow cone around a large common direction \citep{ethayarajh2019contextual}, a property that has been traced to self-attention itself \citep{godey2024anisotropy} and contested \citep{machina2024anisotropy}. Whitening the embeddings improves semantic similarity \citep{su2021whitening}, while for text clustering anisotropy is not necessarily harmful \citep{aitsaada2023anisotropy}. The length of an embedding can carry information of its own, as \citet{oyama2023norm} show for word embeddings. This literature studies how geometry affects similarity and downstream quality. It does not connect geometry to the score a benchmark assigns through a fixed-penalty probe, where length and the size of the common component change the effective regularisation (Section~\ref{sec:background:scaling}).

\subsection{Robustness of leaderboards}\label{sec:related:leaderboards}
Leaderboard rankings can depend on choices that have nothing to do with model quality. The choice of benchmark can decide which method appears best \citep{dehghani2021lottery}; small changes to answer format reorder large language models on multiple-choice leaderboards \citep{alzahrani2024benchmarks}; and leaderboards say little about the utility a given user cares about \citep{ethayarajh2020utility}. Random seeds and data splits add variance that often rivals the reported differences between methods \citep{bouthillier2021accounting}, and aggregating many tasks into one ranking trades diversity against stability \citep{zhang2024tradeoffs}. These studies change the data, the format or the aggregation. The present study holds all of them fixed and changes only the length of the vectors handed to the probe.

\subsection{Research gaps and contributions}\label{sec:related:gaps}
Three gaps follow from the work above. To our knowledge, the dependence of MTEB classification scores on vector length has not been measured, although the probe's penalty is fixed, the scaling identity behind the dependence is standard, and model output lengths vary widely. The consequence for the ranking, as distinct from individual scores, has not been quantified, and no study was found that tests a scale-invariant probe under the benchmark's few-shot protocol. This paper addresses them with a re-scoring framework that runs the benchmark's own pipeline on cached embeddings (Section~\ref{sec:method}), an audit of normalisation across the 254 fully scored English models and 152 Polish models (Section~\ref{sec:setup}), a comparison of the classification ranking at a common footing with the same analysis on a Polish task suite (Section~\ref{sec:results}), and a probe that is invariant to global scale, reported with its cost.

\section{Background and Fundamentals}\label{sec:background}
This section fixes the notation used later: how MTEB turns a frozen embedding model into a classification score, why that score responds to the length of the embedding vectors, how embedding length varies across released models, and which statistics compare two rankings.

\subsection{The MTEB classification protocol}\label{sec:background:protocol}
A classification task in MTEB consists of a labelled training split and a labelled test split \citep{muennighoff2023mteb,enevoldsen2025mmteb}. The benchmark never fine-tunes the model under evaluation. For each of $R=10$ experiments it draws $k$ training examples per class, encodes them together with the full test split, and fits a logistic regression on the frozen vectors. The number of examples per class is $k=8$ by default; individual tasks raise it to 16 or 32. Because the draws use a fixed seed, every model sees the same training texts. Test accuracy averaged over the $R$ experiments is the reported task score, and the classification column of the leaderboard averages these task scores.

The probe is scikit-learn's \texttt{LogisticRegression} with its default settings apart from the iteration cap \citep{pedregosa2011scikit}. Given embeddings $\mathbf{x}_i \in \mathbb{R}^d$ with labels $y_i$, it solves
\begin{equation}
\min_{\mathbf{W},\,\mathbf{b}} \; \frac{1}{2}\lVert \mathbf{W} \rVert_F^2 \;+\; C \sum_{i=1}^{n} \ell\!\left(y_i,\, \mathbf{W}\mathbf{x}_i + \mathbf{b}\right),
\label{eq:probe}
\end{equation}
where $\ell$ is the multinomial cross-entropy, $C=1$, the intercept $\mathbf{b}$ is not penalised, and the L-BFGS solver stops after at most 100 iterations. On tasks with two classes scikit-learn fits a binary logistic loss with a single weight vector, which is equivalent to Eq.~\eqref{eq:probe} with $C=1/2$; the scaling argument of Section~\ref{sec:background:scaling} holds for any $C$. The same probe has been used since the first release of the benchmark and is still the default in release 2.28.6 (Section~\ref{sec:setup}). Nothing in the protocol rescales or normalises the embeddings before the fit.

\subsection{Rescaling and the effective penalty}\label{sec:background:scaling}
Multiplying every embedding by a constant $c>0$ leaves all cosine similarities unchanged, $\cos(c\mathbf{x}_i, c\mathbf{x}_j) = \cos(\mathbf{x}_i, \mathbf{x}_j)$, and the same holds when each vector is divided by its own length. A search system that ranks by cosine similarity returns identical results before and after either operation. The probe in Eq.~\eqref{eq:probe} behaves differently. With $\mathbf{V} = c\mathbf{W}$, so that $\mathbf{W}(c\mathbf{x}_i) = \mathbf{V}\mathbf{x}_i$, the objective on the rescaled inputs becomes
\begin{equation}
\begin{aligned}
&\frac{1}{2c^{2}}\lVert \mathbf{V} \rVert_F^2 + C\, \mathcal{L}(\mathbf{V},\mathbf{b}) \\
&\qquad = \frac{1}{c^{2}}\left[\frac{1}{2}\lVert \mathbf{V} \rVert_F^2 + c^{2}C\, \mathcal{L}(\mathbf{V},\mathbf{b})\right],
\end{aligned}
\label{eq:equivalence}
\end{equation}
where $\mathcal{L}(\mathbf{V},\mathbf{b}) = \sum_{i=1}^{n} \ell\left(y_i,\, \mathbf{V}\mathbf{x}_i + \mathbf{b}\right)$ is the data term of Eq.~\eqref{eq:probe} written in the new weights. Fitting the probe on $c\mathbf{x}$ with inverse penalty $C$ therefore has, in terms of $\mathbf{V}$, the same minimiser as fitting it on $\mathbf{x}$ with inverse penalty $c^{2}C$, and the two minimisers give the same predictions; with the solver stopped after 100 iterations, the fitted weights can still differ from that minimiser. A global rescaling therefore acts as a change of regularisation strength, and a vector length that differs from model to model gives each model a different effective penalty. The scale dependence of $\ell_2$-penalised linear models is standard \citep{hastie2009elements}. MTEB, however, applies one fixed $C$ to models whose output lengths differ by an order of magnitude, which turns that property into a difference between models.

The two ends of the penalty range lead to different classifiers. With few examples per class in hundreds or thousands of dimensions, a training draw is often linearly separable, and when it is, the direction of the fitted weights approaches the maximum-margin separator as the effective penalty weakens \citep{rosset2003margin}. A strong effective penalty keeps the weights small, and the first-order solution is a sum of class-mean differences, close to a nearest-centroid rule. The benchmark lands somewhere between the two ends, and the length of the vectors, not a design decision, determines where. The 100-iteration cap can add a second dependence: on long vectors the solver may stop before convergence, in which case the reported weights depend on the optimiser path as well as on the objective; convergence was not recorded.

\subsection{Embedding length in released models}\label{sec:background:norms}
Whether a model's output has unit length is a packaging decision. Sentence-Transformers pipelines end with an optional \texttt{Normalize} module \citep{reimers2019sentence}; models trained with a cosine or contrastive objective often include it, others return the pooled hidden state as it is. Without normalisation the length of an embedding can carry information of its own; for word embeddings it reflects word frequency and informativeness \citep{oyama2023norm}, and contextual embeddings concentrate in a narrow cone around a large common component \citep{ethayarajh2019contextual,godey2024anisotropy}. Both properties reach the score through the probe. Long vectors face a weak effective penalty; unit-length vectors from a strongly anisotropic model carry class differences that are small in absolute terms, and the fixed penalty suppresses them.

\subsection{Comparing two rankings}\label{sec:background:ranking}
Two leaderboards over the same $N$ models are compared with Kendall's $\tau_b$, which counts concordant and discordant pairs and corrects for ties \citep{kendall1945treatment}. A pair of models is discordant when the two rankings order it differently. The count of discordant pairs is a direct measure of how many head-to-head comparisons change; the count of models whose rank position moves is not, because a single model that rises by $m$ places shifts the positions of the $m$ models it passes even though their scores did not change. Retrieval evaluation has long compared system rankings this way, and, following \citet{voorhees1998variations}, a $\tau$ of about 0.9 or more between two system rankings is commonly read as an equivalent ranking; a value above that level can still contain hundreds of swapped pairs when many systems are ranked, which is why both counts are reported here.

\section{Methodology}\label{sec:method}
\begin{figure}[!htbp]
\centering
\includegraphics[width=\textwidth]{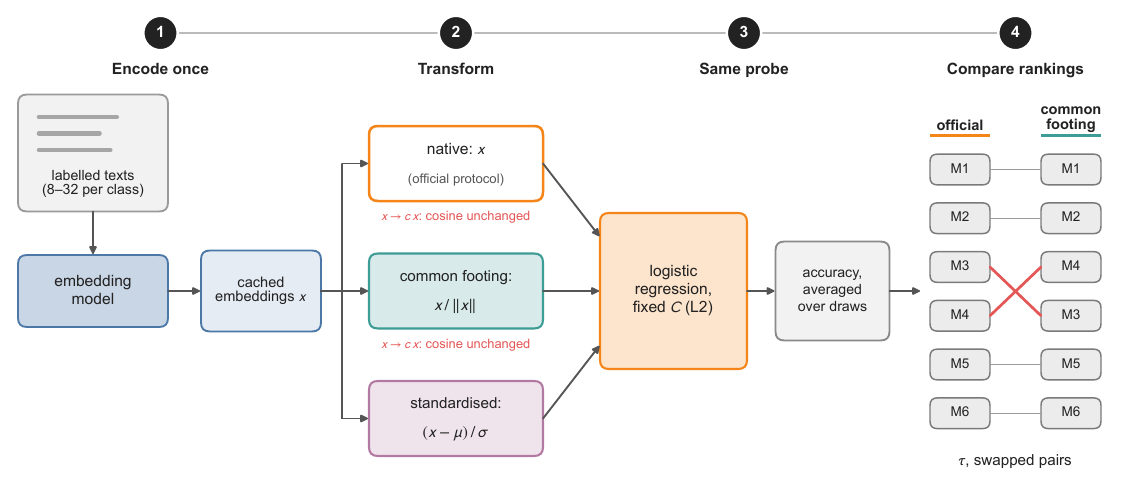}
\caption{Re-scoring framework. (1) Each model encodes the benchmark texts once and the vectors are cached. (2) The cached vectors are passed to the probe unchanged (native, the official protocol), divided by their length (common footing), or standardised per dimension (scale-invariant probe). (3) The same fixed-penalty logistic regression scores every branch. (4) The official ranking is compared with the ranking at the common footing through Kendall's $\tau_b$ and the number of model pairs whose order swaps.}
\label{fig:framework}
\end{figure}

\begin{figure}[!htbp]
\centering
\includegraphics[width=\textwidth]{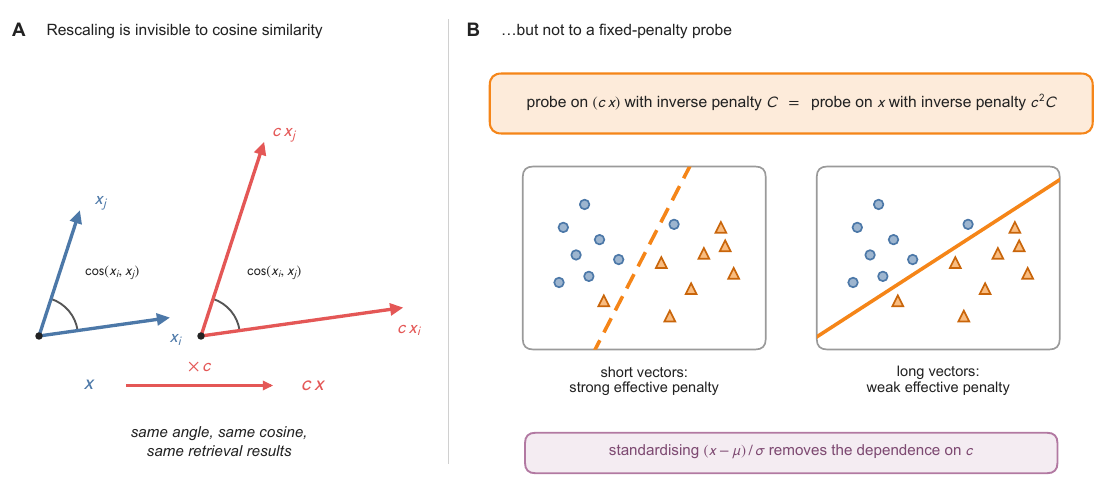}
\caption{Why a rescaling that leaves cosine similarity unchanged still changes the benchmark score. (A) Stretching two embeddings by a factor $c$ preserves the angle between them. (B) For the logistic-regression probe, fitting on $c\mathbf{x}$ with inverse penalty $C$ is equivalent to fitting on $\mathbf{x}$ with inverse penalty $c^{2}C$ (Eq.~\ref{eq:equivalence}); short vectors face a strong effective penalty and a centroid-like boundary, long vectors a weak one and a margin-hugging boundary. Panel B shows one illustrative training set; the two boundaries get different test points right, and which one scores higher depends on the task. Standardising each dimension removes the dependence on $c$.}
\label{fig:mechanism}
\end{figure}

The study asks one counterfactual question of each model: what would its MTEB classification score be if its embeddings had been delivered at a different length, with nothing else changed? Figure~\ref{fig:framework} shows the procedure, and Figure~\ref{fig:mechanism} the mechanism it tests.

\subsection{Re-scoring through the benchmark's own pipeline}\label{sec:method:rescoring}
Every score in this study is produced by the \texttt{mteb} package itself rather than by a re-implementation of its protocol. A thin wrapper sits between the model and the benchmark: on the first call it encodes the texts and stores the vectors on disk, keyed by the SHA-256 hash of each text; on every later call it reads the stored vectors and applies a transformation $g$ before handing them to the unchanged evaluation code. The training draws, the seeds, the language subsets, the prompts that instruction-tuned models receive and the probe all come from the benchmark. Encoding each text once also means that the different settings of $g$ compare the same vectors, so any score difference between them is caused by $g$ alone.

The wrapper is checked against the official leaderboard before any comparison is made. With $g$ set to the identity, the re-scored value of each model and task is compared with the value stored in the benchmark's public results repository (Section~\ref{sec:setup}).

\subsection{Footings}\label{sec:method:footings}
Two transformations of the cached vectors define the main footings. The native footing, $g(\mathbf{x}) = \mathbf{x}$, is the official protocol. The common footing divides every vector by its Euclidean length,
\begin{equation}
g_{\mathrm{unit}}(\mathbf{x}) = \frac{\mathbf{x}}{\lVert \mathbf{x} \rVert_2},
\label{eq:unit}
\end{equation}
which places all models on the unit sphere, where models that normalise their outputs already are. For such a model, $g_{\mathrm{unit}}$ of Eq.~\eqref{eq:unit} is the identity, and an official score computed from the vectors it returns is already its score at the common footing. Scores that the benchmark ran itself were, with few exceptions, computed that way; many scores imported from model cards were not (Section~\ref{sec:results:large}). The main ranking keeps both at their official values, and Section~\ref{sec:conclusion:limits} gives the ranking with the imported ones replaced. Only models that ship vectors of other lengths then need re-scoring to move the whole classification ranking to the common footing. Two further footings, $0.1\,g_{\mathrm{unit}}$ and $10\,g_{\mathrm{unit}}$, put all models on a common sphere of a different radius and serve as alternative settings for the score-level sweep of Section~\ref{sec:results:scores} and for a ranking check on the subset of models encoded for it (Section~\ref{sec:results:ranking}); at these lengths the normalised models change as well, so the check needs their vectors too.

Some official scores were computed with older releases of the benchmark, and a few of them do not reproduce with the current one. Replacing such a score with a re-scored value would mix two protocol versions in one ranking. The score of model $m$ on task $t$ at the common footing is therefore obtained by applying the measured change to the official value,
\begin{equation}
s^{\star}_{m,t} \;=\; s^{\mathrm{off}}_{m,t} \;+\; \left(s^{\mathrm{unit}}_{m,t} - s^{\mathrm{nat}}_{m,t}\right),
\label{eq:delta}
\end{equation}
where $s^{\mathrm{unit}}$ and $s^{\mathrm{nat}}$ are both re-scored with the current release on the same cached vectors. For models that are not re-scored, $s^{\star}_{m,t} = s^{\mathrm{off}}_{m,t}$. The correction is exact when the native re-score reproduces the official score; where it does not, it assumes that the difference adds to the effect of rescaling, and Section~\ref{sec:results:ranking} reports the analysis with the models for which that assumption is weakest kept at their official scores. The direct substitution $s^{\star}_{m,t} = s^{\mathrm{unit}}_{m,t}$ is reported as a secondary analysis.

\subsection{A scale-invariant probe}\label{sec:method:fix}
Whether a small change to the probe removes the dependence on vector length is the second question. The standardised probe fits a per-dimension mean $\boldsymbol{\mu}$ and standard deviation $\boldsymbol{\sigma}$ on the training draw and passes $(\mathbf{x}-\boldsymbol{\mu})/\boldsymbol{\sigma}$ to the same logistic regression with the same $C$ and iteration cap. Multiplying the inputs by $c$ multiplies $\boldsymbol{\mu}$ and $\boldsymbol{\sigma}$ by $c$ as well, so the standardised inputs, and every prediction, are unchanged; the same argument covers a different positive scale on each dimension. The standardised probe removes the global scale from the score. It does not make a normalised and an unnormalised version of the same model equivalent, because dividing each vector by its own length is not a global rescaling.

Tuning $C$ by cross-validation is the textbook alternative and the one SentEval adopted \citep{conneau2018senteval}. Because rescaling by $c$ maps to $c^{2}C$, a grid of candidate values that is wide and fine enough absorbs a global scale. With eight examples per class, however, four-fold cross-validation leaves six examples per class for fitting and two for validation in each fold, so the selected penalty is itself noisy. The study runs this probe, with $C$ chosen by four-fold stratified cross-validation over 21 log-spaced values between $10^{-4}$ and $10^{6}$ and an iteration cap of 1000, as a secondary arm on the eight most downloaded re-scored models.

\subsection{Comparing the rankings}\label{sec:method:ranking}
Models are ranked by the mean of their task scores, once with the official values and once with $s^{\star}$. Agreement between the two rankings is summarised by Kendall's $\tau_b$ and by the number of discordant pairs,
\begin{equation}
D \;=\; \sum_{m<m'} \mathbb{1}\!\left[\left(\bar{s}^{\mathrm{off}}_{m} - \bar{s}^{\mathrm{off}}_{m'}\right)\left(\bar{s}^{\star}_{m} - \bar{s}^{\star}_{m'}\right) < 0\right],
\label{eq:discordant}
\end{equation}
where $\bar{s}$ denotes the mean over tasks. Every discordant pair contains at least one re-scored model, because models that are not re-scored keep their official values. Models whose rank changes are counted in two groups: re-scored models whose own score moved, and models that kept their score but shift position because others pass them.

A swap can be an artefact of the ten training draws. To separate robust swaps from fragile ones, the per-experiment differences $s^{\mathrm{unit}}_{m,t,r} - s^{\mathrm{nat}}_{m,t,r}$, $r = 1,\dots,10$, are resampled with replacement within each task ($B = 2000$ resamples), which gives a bootstrap distribution of each re-scored model's mean change. A swap of models $m$ and $m'$ is counted as robust when the 95\% percentile interval of $(\bar{s}^{\star}_{m} - \bar{s}^{\star}_{m'})$ excludes zero on the side opposite to the official order. The criterion holds the official scores and the test sets fixed and resamples each re-scored model's draws independently, so it asks whether the estimated change is distinguishable from draw-to-draw variation, not whether the official order itself is certain. The dated plan first specified a stricter rule in which the intervals under both footings exclude zero; it was replaced by the single-interval rule before the full result was computed.

\subsection{Second implementation}\label{sec:method:independent}
The main numbers rest on one software path, so a second script recomputes them without calling the benchmark's evaluation code. It reads the cached vectors directly, re-implements the training draws (the benchmark shuffles the previous permutation with a fixed seed before each draw and keeps the first $k$ examples of each class), fits a fresh logistic regression per draw, and computes the rankings, $\tau_b$ and $D$ with its own code. Only the task data are loaded through the benchmark's loader. Code, the saved per-draw scores and a synthetic-data demonstration are public at \url{https://github.com/researchbackup27-sudo/mteb-probe-scale} \citep{daga2026mtebprobescale_code} (see the Data and code availability statement).

\section{Experimental Setup}\label{sec:setup}
The experiments use release 2.28.6 of the benchmark, a frozen snapshot of its public results, and two model populations, one English and one Polish.

\subsection{Benchmark release and official scores}\label{sec:setup:benchmark}
Scores were computed on 14 and 15 December 2026, those of the ten larger models of Section~\ref{sec:results:large} on 16 December, and those without the \texttt{Normalize} module on 25 December. All runs used \texttt{mteb} 2.28.6, released on 12 December 2026 and the latest release when the experiments began. The classification probe in this release is the one described in Section~\ref{sec:background:protocol}. The same probe, with the same penalty and iteration cap, appears in release 1.14.0 and on the development branch as of 14 December 2026; the latest change to the classification code before the experiments converts half-precision embeddings to a type the probe accepts and does not rescale them. Official scores were read from the benchmark's public results repository at commit \texttt{b9df485} (13 December 2026) with the package's own result loader. AmazonCounterfactual has two English subsets; MTEB(eng, v2) ranks on \texttt{en}, so that subset is used here.

The English population is defined by the MTEB(eng, v2) benchmark, whose classification category contains eight tasks: Banking77, IMDb, MTOPDomain, MassiveIntent, MassiveScenario, ToxicConversations, TweetSentimentExtraction and AmazonCounterfactual. Five of them draw $k=8$ training examples per class, ToxicConversations draws 16, and TweetSentimentExtraction and AmazonCounterfactual draw 32. A model enters the population when the results repository holds an official score for it on all eight tasks; 254 models qualify. The Polish population, used for the second task suite, is defined in the same way by the seven classification tasks of MTEB(pol, v1) (AllegroReviews, CBD, PolEmo2.0-IN, PolEmo2.0-OUT, PAC, and the Polish subsets of MassiveIntent and MassiveScenario) and contains 152 models. Table~\ref{tab:populations} summarises both populations.

\begin{table}[!htbp]
\centering
\caption{The two model populations. A model is included when official scores exist for every classification task of the benchmark. Normalisation status comes from the model's Sentence-Transformers configuration or, for models with a custom loader, from the loader code (Section~\ref{sec:setup:audit}); ``probably'' marks the loader-code cases. API: closed models served through an interface, whose output cannot be inspected. Unknown: no configuration could be read.}
\label{tab:populations}
\resizebox{\textwidth}{!}{
\begin{tabular}{|l|c|c|c|c|c|c|c|}
\hline
Benchmark & Classification tasks & Models with all scores & Normalised (probably) & Unnormalised (probably) & API & Unknown & Re-scored in this study \\
\hline
MTEB(eng, v2) & 8 & 254 & 105 (+22) & 58 (+7) & 26 & 36 & \nRescEN \\
\hline
MTEB(pol, v1) & 7 & 152 & 72 (+5) & 41 (+3) & 10 & 21 & \nRescPL \\
\hline
\end{tabular}}
\end{table}

\subsection{Normalisation audit}\label{sec:setup:audit}
The audit asks, for every model in a population, whether the vectors that reach the probe have unit length. For models loaded through the generic Sentence-Transformers wrapper, the answer is in the model's \texttt{modules.json}: the pipeline normalises exactly when it contains a \texttt{Normalize} module. For models with a custom loader in the benchmark package, the loader source was searched for an explicit normalisation step; a loader without one, whose model also lacks a \texttt{Normalize} module, is counted as probably unnormalised. Closed models served through an interface cannot be inspected and are left out of the count. The re-scoring run measures the mean length of every re-scored model's vectors, which checks the audit for those models.

\subsection{Models selected for re-scoring}\label{sec:setup:selection}
Only unnormalised models change at the common footing (Section~\ref{sec:method:footings}), so re-scoring targets them. Three conditions decided which of them were re-scored. Models above 600 million parameters were excluded on memory and time grounds; one 7.1-billion-parameter model (Linq-Embed-Mistral) was attempted and stopped by a memory guard during loading. It and nine other models above the limit were later run on a GPU and are reported separately (Section~\ref{sec:results:large}). Models whose loading requires executing code shipped with the model repository were excluded (six English models, among them cde-small-v1 and v2 and stella\_en\_400M\_v5). Finally, models that failed to load with the installed library versions were recorded and skipped (\nFailEN{} English models; one of them, gte-base-en-v1.5, failed because it needs repository code and is counted here, not among the six). The remaining models were run in order of priority, most downloaded first and then highest official classification rank, so that a time limit would cut the least used models. Of the 65 models the audit flags, 16 exceed 600 million parameters, six need repository code and \nFailEN{} failed to load; 39 were re-scored, and two of them (bekko-embedding-v1-a25m and -a8m, listed as probably unnormalised) returned unit-length vectors when measured and are treated as normalised, which leaves 37. The re-scored set is therefore a selected subset, not a random sample of unnormalised models.

IMDb accounts for 95\% of the test-set tokens of the eight English tasks (counted with the tokeniser of one 7-billion-parameter model), since its 25{,}000 test reviews average more than 300 tokens. It was re-scored for four of the smallest models as a check and held at its official value for the rest; the primary ranking therefore uses the mean over the other seven tasks, and the eight-task mean with official IMDb values is reported alongside it.

\subsection{Statistical analysis}\label{sec:setup:stats}
Agreement between rankings is measured with Kendall's $\tau_b$ and the discordant-pair count of Eq.~\eqref{eq:discordant}; robust swaps use the bootstrap of Section~\ref{sec:method:ranking} with $B = 2000$ resamples and seed 0. The per-model change $s^{\mathrm{unit}} - s^{\mathrm{nat}}$ is tested per task with a Wilcoxon signed-rank test across re-scored models, Holm-corrected over the seven tasks, and summarised by its median and the matched-pairs rank-biserial correlation. The criteria for calling the ranking effect absent, weak or present were fixed in the authors' dated analysis plan, an internal time-stamped document rather than a public registration, before the full re-scoring finished: the effect counts (paraphrasing the plan) as absent if $\tau_b \geq 0.99$, fewer than five models move because of their own re-score, and no swap is robust, and as weak if $\tau_b$ lies between 0.97 and 0.99 or the changes are confined to the lower half of the ranking. The plan also required at least 80\% of re-scored model-task cells to reproduce their official score within 0.5 points under the native footing before any rank number is reported; the English re-scoring meets this requirement, while the Polish one does not and its rank numbers are reported as supportive only (Section~\ref{sec:results:polish}). The plan further required the direction of rank changes to hold at $0.1$ and $10$ times unit length (Section~\ref{sec:results:ranking}). Several re-scored models belong to the same model family, so the per-task tests treat related models as independent and their $p$-values, bootstrap intervals and rank correlations are best read as descriptive. The intervals in Table~\ref{tab:taskchange} resample models, whereas the plan specified paired intervals over the ten experiments of each model.

\subsection{Implementation and reproducibility}\label{sec:setup:hardware}
Each model was encoded once with PyTorch, except for 28 normalising models that were encoded a second time without their final \texttt{Normalize} module (Section~\ref{sec:results:large}). Eleven of these 28 were also encoded, again without that module, for ToxicConversations with the setting of release 1.2.0. Probes and statistics ran on CPU. The ten larger models were encoded on NVIDIA T4 GPUs; \texttt{transformers} was at release 5.27.1 for six of them, 5.5.0 for one and 4.51.3 for the three whose code needs an older release. The embeddings were cached on disk during the runs and deleted afterwards; \texttt{rescore.py}, \texttt{rescore\_raw.py} and \texttt{toxic\_old\_setting.py} regenerate them. The analysis scripts read only saved outputs.

\section{Results and Discussion}\label{sec:results}
This section first checks that re-scoring reproduces the official numbers. It then measures how much a model's classification score changes when only its vector length changes, what that does to the classification ranking, and whether a scale-invariant probe removes the dependence on global scale. The same analysis on the Polish benchmark and a discussion close the section.

\subsection{Reproduction of the official scores}\label{sec:results:repro}
Before any comparison, each re-scored model was run through the benchmark's pipeline with its vectors unchanged and compared with the value stored in the official results repository. Table~\ref{tab:repro} gives the agreement per task for the 37 re-scored models. Over the seven tasks, 90\% of model-task cells agree within half a percentage point, and the median absolute difference is below 0.02 points on every task. Three models (Arabic-MiniLM-L12-v2-all-nli-triplet, mmlw-roberta-base and mmlw-roberta-large) account for 21 of the 26 cells that do not agree. Their native scores fall 5 to 49 points below the official values on each of the seven tasks, for reasons this study could not establish; candidate causes are a different model revision or prompt configuration when the official scores were produced. The other five cells belong to four models. Four of them are on ToxicConversations (one of these for bekko-static-embedding-v1), where the native scores lie 2.7 to 4.9 points below the official ones, and two of those official values were taken from the model card, with no benchmark release recorded. The fifth is AmazonCounterfactual for bekko-static-embedding-v1, 7.5 points below. The two bekko-static-embedding-v1 cells are explained by official scores that equal our unit-length scores (Section~\ref{sec:results:large}). By the stricter rule that flags a model when any task is more than half a point off, \enAnyOff{} of the 37 models differ somewhere. The delta correction of Eq.~\eqref{eq:delta} removes these offsets from the comparison, and a sensitivity analysis keeps the three non-reproducing models at their official scores (Section~\ref{sec:results:ranking}).

\begin{table}[!htbp]
\centering
\caption{Agreement between re-scored native scores and the official MTEB values for the 37 re-scored models, per task. Columns give the share of model-task cells within 0.5 and 0.01 percentage points (pp) of the official value, the median absolute difference, and the share within 0.5 pp after removing three models that do not reproduce on any task.}
\label{tab:repro}
\begin{tabular}{|l|c|c|c|c|}
\hline
Task & $\leq$0.5 pp & $\leq$0.01 pp & Median $|\Delta|$ (pp) & $\leq$0.5 pp, without 3 \\
\hline
Banking77 & 0.92 & 0.62 & 0.003 & 1.00 \\
\hline
MTOPDomain & 0.92 & 0.76 & 0.005 & 1.00 \\
\hline
MassiveIntent & 0.92 & 0.57 & 0.007 & 1.00 \\
\hline
MassiveScenario & 0.92 & 0.57 & 0.007 & 1.00 \\
\hline
ToxicConversations & 0.81 & 0.68 & 0.005 & 0.88 \\
\hline
TweetSentimentExtraction & 0.92 & 0.49 & 0.011 & 1.00 \\
\hline
AmazonCounterfactual & 0.89 & 0.35 & 0.015 & 0.97 \\
\hline
All seven tasks & 0.90 & 0.58 & -- & 0.98 \\
\hline
\end{tabular}
\end{table}

\subsection{Vector length moves individual scores}\label{sec:results:scores}
\begin{figure}[!htbp]
\centering
\includegraphics[width=0.6\textwidth]{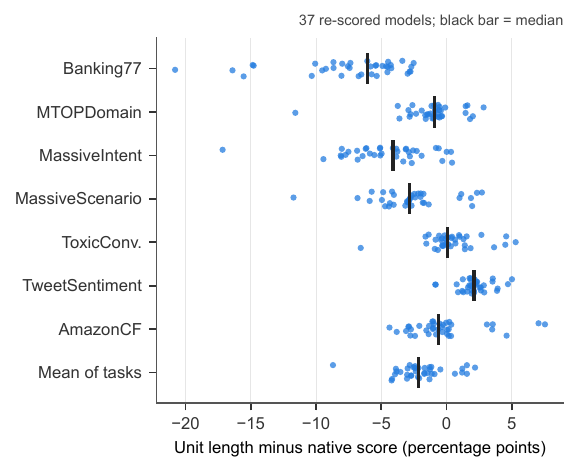}
\caption{Per-model change in classification accuracy when embeddings are divided by their length, by task (37 unnormalised models). Each dot is one model; the black bar marks the median. Negative values mean the model scores lower at unit length than as shipped.}
\label{fig:scorechange}
\end{figure}

Putting each re-scored model's vectors at unit length, with nothing else changed, lowers its mean classification score by a median of 2.15 points (Table~\ref{tab:taskchange}). The change is not uniform across tasks, and its sign depends on the task. On Banking77, all 37 models score lower at unit length, by a median of 6.07 points; MassiveIntent and MassiveScenario follow with medians of $-4.12$ and $-2.82$ points. TweetSentimentExtraction moves the other way: 35 of 37 models score higher at unit length, by a median of 2.09 points. ToxicConversations and AmazonCounterfactual show no consistent direction after Holm correction. Figure~\ref{fig:scorechange} shows the spread across models.

\begin{table}[!htbp]
\centering
\caption{Change in MTEB classification accuracy when the vectors of 37 unnormalised models are divided by their length (unit minus native, percentage points). Mean with 95\% bootstrap confidence interval over models; Wilcoxon signed-rank test across models, Holm-corrected over the seven tasks; $r$: matched-pairs rank-biserial correlation. The last two columns report, for the 29 re-scored models with a complete sweep, the median change of the unit-length score when all vectors are multiplied by 0.1 or 10 (Section~\ref{sec:results:scores}).}
\label{tab:taskchange}
\resizebox{\textwidth}{!}{
\begin{tabular}{|l|c|c|c|c|c|c|c|}
\hline
Task & Median & Mean [95\% CI] & Models lower at unit length & Holm $p$ & $r$ & $\times 0.1$ vs.\ unit & $\times 10$ vs.\ unit \\
\hline
Banking77 & $-6.07$ & $-7.38$ [$-8.79$, $-6.10$] & 37/37 & $1.0\times10^{-10}$ & $-1.00$ & $-8.65$ & $+7.56$ \\
\hline
MTOPDomain & $-0.94$ & $-1.14$ [$-1.97$, $-0.47$] & 31/37 & $7.7\times10^{-3}$ & $-0.57$ & $-2.51$ & $+1.08$ \\
\hline
MassiveIntent & $-4.12$ & $-4.63$ [$-5.76$, $-3.59$] & 34/37 & $1.8\times10^{-9}$ & $-0.98$ & $-4.27$ & $+5.09$ \\
\hline
MassiveScenario & $-2.82$ & $-2.74$ [$-3.64$, $-1.87$] & 31/37 & $1.3\times10^{-6}$ & $-0.87$ & $-3.66$ & $+3.29$ \\
\hline
ToxicConversations & $+0.08$ & $+0.45$ [$-0.22$, $+1.09$] & 17/37 & 0.20 & $+0.24$ & $+0.01$ & $-0.55$ \\
\hline
TweetSentimentExtraction & $+2.09$ & $+2.15$ [$+1.77$, $+2.53$] & 2/37 & $8.7\times10^{-10}$ & $+0.99$ & $-0.80$ & $-1.90$ \\
\hline
AmazonCounterfactual & $-0.64$ & $-0.24$ [$-1.04$, $+0.66$] & 24/37 & 0.19 & $-0.32$ & $-0.72$ & $+0.76$ \\
\hline
Mean of seven tasks & $-2.15$ & $-1.93$ [$-2.59$, $-1.30$] & 31/37 & -- & $-0.83$ & $-3.28$ & $+2.44$ \\
\hline
\end{tabular}}
\end{table}

\begin{figure}[!htbp]
\centering
\includegraphics[width=\textwidth]{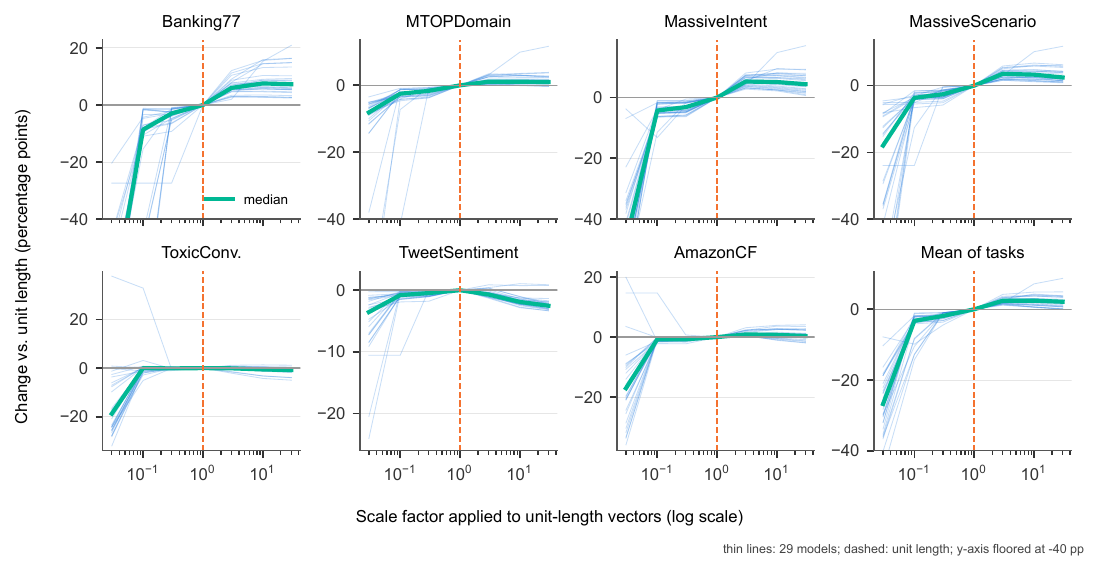}
\caption{Accuracy of the official probe as a function of a common scale factor applied to unit-length embeddings, relative to unit length, for each task and for the mean of the seven tasks. Thin lines: individual models; thick line: median; dashed line: unit length. Scale factors: 0.03, 0.1, 0.3, 1, 3, 10 and 30. Values below $-40$ points are clipped.}
\label{fig:scalecurves}
\end{figure}

The sign pattern is consistent with the mechanism in Section~\ref{sec:background:scaling}. Unit length gives these models a stronger effective penalty than their native length did. Banking77, MassiveIntent and MassiveScenario have 77, 60 and 18 classes with eight training examples each, a setting where a weakly penalised, margin-seeking fit separates many classes better; TweetSentimentExtraction has three classes and 32 examples per class; there the move to unit length helps, but the scale sweep (Figure~\ref{fig:scalecurves}) shows that scaling unit vectors by 0.1 (a stronger penalty) or by 10 (a weaker one) both cost accuracy, so the stronger penalty helps only up to a point. Global scale alone therefore changes scores, although the sweep does not show that it explains all of the native-to-unit change, which also removes per-text length differences. The figure shows the effect of scale without reference to any model's native length and covers the 29 re-scored models whose cached vectors were complete for all seven tasks when the sweep ran. Starting from unit-length vectors and multiplying them by a common factor, the mean over tasks rises by a median of 2.44 points at $\times 10$ and falls by 3.28 points at $\times 0.1$, and all 29 models score higher on the seven-task mean at $\times 10$ than at unit length. A model's score is therefore a function of the length at which its vectors happen to arrive, with a slope that differs from task to task. Native length does not predict the size of the change. The Spearman correlation between native length and the seven-task change is \rhoAll{} ($p = \rhoAllP$; Figure~\ref{fig:normchange}), but it comes from the six static models, all of which gain at unit length and three of which have the longest vectors in the set; among the other \nNS{} models it is $\rhoNS$ ($p = \rhoNSP$). A plausible reason, not tested here, is that what matters is the size of the class-dependent differences relative to the penalty, which also depends on how anisotropic the embeddings are.

\subsection{Consequences for the classification ranking}\label{sec:results:ranking}
Moving the 37 re-scored models to the common footing reorders the seven-task classification ranking of 254 models (Table~\ref{tab:ranking}). The other models keep their official scores. Those of normalised models that the benchmark ran itself are, with few exceptions, already at the common footing. Scores imported from model cards, and those of unnormalised or unaudited models that were not re-scored, may have been computed at either length (Section~\ref{sec:results:large}), so the comparison ranking is only partly on the common footing. Kendall's $\tau_b$ between the official ranking and the ranking at the common footing is 0.956, below the threshold of 0.99 set in the dated plan for an absent effect and below 0.97 for a weak one. Of the 32{,}131 model pairs, 710 change order, and 546 of these swaps are robust, that is, stable when the ten training draws are resampled. In the primary analysis every re-scored model changes position, 36 of them after a change of at least half a point in their own score, and another 125 models change position only because re-scored models pass them. The second script reproduces $\tau_b$ and the 710 swaps exactly.

\begin{table}[!htbp]
\centering
\caption{Agreement between the official MTEB(eng, v2) classification ranking of 254 models and the ranking with the 37 unnormalised models at unit length. Primary: mean of the seven non-IMDb tasks with the delta correction of Eq.~\eqref{eq:delta}. Robust swaps: bootstrap 95\% interval of the new gap excludes zero (Section~\ref{sec:method:ranking}). Passed: models whose position changes only because re-scored models pass them.}
\label{tab:ranking}
\resizebox{\textwidth}{!}{
\begin{tabular}{|l|c|c|c|c|c|c|c|}
\hline
Analysis & Re-scored models & Kendall's $\tau_b$ & Swapped pairs & Robust swaps & Moved by own score & Passed & Largest move \\
\hline
Primary (7 tasks, delta-corrected) & 37 & 0.956 & 710 & 546 & 37 & 125 & 57 \\
\hline
8 tasks, IMDb at official values & 37 & 0.967 & 528 & 415 & 36 & 119 & 45 \\
\hline
Direct substitution of unit scores & 37 & 0.942 & 933 & 545 & 37 & 135 & 151 \\
\hline
Three non-reproducing models at official scores & 34 & 0.964 & 582 & 440 & 34 & 128 & 57 \\
\hline
Second implementation (primary definition) & 37 & 0.956 & 710 & -- & 37 & -- & -- \\
\hline
\end{tabular}}
\end{table}

Most of the moves go down, with 30 of the 37 re-scored models falling and 7 rising (Figure~\ref{fig:rankslope}). Six of the seven that rise are static word-embedding models (bekko-static-embedding-v1, three Model2Vec distillations and two static models from Sentence-Transformers); the seventh is silma-embeddding-matryoshka-v0.1. Mean native length does not separate the two groups, because the static models include both the longest vectors in the set (114 to 165) and moderate ones (24 to 29). Eleven of the re-scored models sit in the upper half of the official ranking, at ranks 78 to 127, and all eleven fall at the common footing, by between 3 and 57 places (Table~\ref{tab:tophalf}). Two of the three largest moves in that group belong to models that do not reproduce their official scores, and for these models the delta correction rests on its additivity assumption. With the three non-reproducing models kept at their official scores, $\tau_b$ is 0.964 with 582 swaps, 440 of them robust, and the largest move is still 57 places. None of the re-scored models ranks in the official top 77, because the unnormalised models near the top were outside the planned size limit or could not be loaded. Of the official top 20, \taTopTwentyUn{} are unnormalised and both exceed 600 million parameters, and \taTopTwentyApi{} are closed models served through an interface; one could not be audited. Of the top 77, \taTopSeventysevenUn{} are unnormalised, of which \taTopSeventysevenBig{} exceed 600 million parameters, \taTopSeventysevenCode{} need code from the model repository and \taTopSeventysevenFail{} failed to load, while \taTopSeventysevenApi{} are closed and \taTopSeventysevenUnk{} could not be audited. The primary analysis therefore leaves the upper part of the ranking unmeasured; Section~\ref{sec:results:large} reports ten larger models.

\begin{table}[!htbp]
\centering
\caption{Re-scored models in the upper half of the official classification ranking (254 models): official rank, rank at the common footing, mean native vector length, and change of the seven-task mean (percentage points). $^{\dagger}$Native scores do not reproduce the official values (Section~\ref{sec:results:repro}).}
\label{tab:tophalf}
\begin{tabular}{|l|c|c|c|c|}
\hline
Model & Official rank & Unit-length rank & Native length & Change (pp) \\
\hline
prdev/mini-gte & 78 & 81 & 16.8 & $-0.48$ \\
\hline
llmrails/ember-v1 & 82 & 94 & 18.3 & $-1.14$ \\
\hline
sdadas/mmlw-roberta-large$^{\dagger}$ & 84 & 136 & 19.6 & $-3.95$ \\
\hline
sdadas/mmlw-e5-large & 87 & 122 & 20.0 & $-2.98$ \\
\hline
mixedbread-ai/mxbai-embed-large-v1 & 97 & 109 & 18.2 & $-1.46$ \\
\hline
WhereIsAI/UAE-Large-V1 & 99 & 106 & 18.5 & $-1.30$ \\
\hline
sdadas/mmlw-e5-base & 103 & 135 & 16.5 & $-2.72$ \\
\hline
mixedbread-ai/mxbai-embed-2d-large-v1 & 104 & 129 & 16.6 & $-2.41$ \\
\hline
sdadas/mmlw-roberta-base$^{\dagger}$ & 107 & 163 & 15.8 & $-4.17$ \\
\hline
sdadas/mmlw-e5-small & 121 & 178 & 9.3 & $-3.83$ \\
\hline
MongoDB/mdbr-leaf-mt & 127 & 148 & 16.7 & $-1.71$ \\
\hline
\end{tabular}
\end{table}

The unit length is one choice of common length among many. The dated plan also asked whether the rank changes keep their direction at $0.1$ and $10$ times unit length. For this check, \altNorm{} normalised models with official scores on all seven tasks were encoded (four more could not be loaded) and swept at the three lengths together with the \altRes{} re-scored models, and each model's score at length $c$ was formed with the delta correction of Eq.~\eqref{eq:delta}. The independent probe used for the sweep reproduces the benchmark pipeline exactly at unit length for the re-scored models and to within \altNormShiftTask{} points per task for the normalised ones; its agreement at the other two lengths was not checked. Native re-scores of the \altNorm{} normalised models lie within half a point of their official values in \altNormRepro\% of model-task cells, above the 80\% the plan set for re-scored models, but in only \altNormReproBank\% on Banking77, so this check, like the Polish analysis, is read as supportive only. Ranks are taken within these \altN{} models (\altPairs{} pairs), so at unit length \altDownUnit{} re-scored models fall and \altUpUnit{} rise, against 30 and 7 in the 254-model ranking. At unit length the normalised models' seven-task means change by at most \altNormShiftMean{} points and no pair of two normalised models swaps, whereas at $\times 0.1$ and $\times 10$ every model's vectors are rescaled, the normalised ones included, so the $\tau_b$ values and swap counts in the three columns of Table~\ref{tab:altfoot} describe different perturbations and are not compared with each other. For each re-scored model, the check records whether its rank change keeps its sign. At ten times unit length \altSameTen{} of the \altRes{} keep it and one stays at its official rank. At one tenth only \altSameTenth{} do, and more re-scored models move up than down, although their seven-task means fall by a median of \altMedResTenth{} points, against \altMedNormTenth{} for the normalised models. The normalised models' losses are very uneven, a quarter of them losing \altLossQTenth{} points or more and one losing \altLossMaxTenth{}, and many re-scored models pass them. The sign of the rank change is therefore mostly preserved when every model's length is multiplied by ten and much less so when it is divided by ten. The plan required the direction to hold at both lengths, so this pre-specified check is not met.

\begin{table}[!htbp]
\caption{Official seven-task ranking against rankings at three common lengths, within the \altN{} models encoded for this check (\altRes{} re-scored, \altNorm{} normalised). Scores at each length use the delta correction of Eq.~\eqref{eq:delta}. Same direction: re-scored models whose rank moves the same way as at unit length (one re-scored model stays at its official rank at $\times 10$ and is not counted). In the unit-length column the normalised models' seven-task means change by at most \altNormShiftMean{} points and no pair of two normalised models swaps; at $\times 0.1$ and $\times 10$ every model is rescaled, so those columns also count pairs of two normalised models and are not directly comparable with the unit-length column. The three re-scored models that do not reproduce their official scores are included.}\label{tab:altfoot}
\centering
\small
\resizebox{0.6\textwidth}{!}{
\begin{tabular}{|l|c|c|c|}
\hline
Quantity & $\times 0.1$ & Unit & $\times 10$ \\
\hline
Kendall's $\tau_b$ & \altTauTenth & \altTauUnit & \altTauTen \\
\hline
Swapped pairs (of \altPairs) & \altSwapTenth & \altSwapUnit & \altSwapTen \\
\hline
Re-scored models falling / rising & \altDownTenth{} / \altUpTenth & \altDownUnit{} / \altUpUnit & \altDownTen{} / \altUpTen \\
\hline
Largest move (places) & \altMaxTenth & \altMaxUnit & \altMaxTen \\
\hline
Same direction as unit & \altSameTenth & -- & \altSameTen \\
\hline
\end{tabular}}
\end{table}

\subsection{Larger models and mixed conventions in the official scores}\label{sec:results:large}
The dated plan limited re-scoring to models of up to 600 million parameters. As an exploratory extension that was not part of the plan, ten larger unnormalised models with official ranks between 13 and 81 were run through the same pipeline on NVIDIA T4 GPUs, all but stella\_en\_1.5B\_v5 in half precision. Of the twelve models ranked above Giga-Embeddings-instruct, nine normalise their output according to the audit and three are closed, so Giga-Embeddings-instruct is the highest-ranked model that the audit marks as unnormalised. The ten models are kept out of Table~\ref{tab:ranking}. Table~\ref{tab:large} counts the tasks on which each model's official score lies within half a point of the score computed here, once with raw vectors and once with unit-length vectors. Three models do not reproduce at either length: bge-en-icl and LGAI-Embedding-Preview miss on all seven tasks and bge-multilingual-gemma2 on six. A different prompt setup is a likely cause. Release 2.28.6 sends no instruction to any of the three, and the official scores of bge-en-icl and bge-multilingual-gemma2 were reported by the authors on the model cards.

\begin{table}[!htbp]
\centering
\caption{Ten unnormalised models above 600 million parameters, ordered by official seven-task rank among 254 models. Precision: number format of the model weights. Norm: mean $\ell_2$ length of the native vectors on Banking77. Official score matches: tasks, out of seven, on which the official score lies within 0.5 points of the score computed here with raw vectors, with unit-length vectors, or with at least one of the two. Rank if all raw / all unit: rank when all seven of the model's scores are computed with raw or with unit-length vectors and the other 253 models keep their official scores; not given for models that match on fewer than five tasks. Change: unit minus raw, mean of the seven tasks, in percentage points.}
\label{tab:large}
\resizebox{\textwidth}{!}{%
\begin{tabular}{|l|c|c|c|c|c|c|c|c|c|}
\hline
 & & & & \multicolumn{3}{c|}{Official score matches} & \multicolumn{2}{c|}{Rank if all} & \\
\hline
Model & Precision & Norm & Official rank & Raw & Unit & Either & Raw & Unit & Change (pp) \\
\hline
ai-sage/Giga-Embeddings-instruct & bfloat16 & 35 & 13 & 5 & 6 & 7 & 13 & 14 & $-0.06$ \\
\hline
Salesforce/SFR-Embedding-2\_R & float16 & 349 & 17 & 5 & 5 & 7 & 15 & 23 & $-0.46$ \\
\hline
GeoGPT-Research-Project/GeoEmbedding & bfloat16 & 285 & 25 & 1 & 7 & 7 & 39 & 25 & $+1.72$ \\
\hline
BAAI/bge-en-icl & float16 & 253 & 27 & 0 & 0 & 0 & -- & -- & $-0.96$ \\
\hline
annamodels/LGAI-Embedding-Preview & float16 & 247 & 30 & 0 & 0 & 0 & -- & -- & $-0.59$ \\
\hline
NovaSearch/stella\_en\_1.5B\_v5 & float32 & 55 & 35 & 3 & 4 & 5 & 38 & 38 & $+0.00$ \\
\hline
BAAI/bge-multilingual-gemma2 & bfloat16 & 173 & 39 & 1 & 0 & 1 & -- & -- & $-0.04$ \\
\hline
Linq-AI-Research/Linq-Embed-Mistral & float16 & 134 & 66 & 3 & 5 & 6 & 65 & 67 & $-0.93$ \\
\hline
BidirLM/BidirLM-Omni-2.5B-Embedding & bfloat16 & 89 & 68 & 7 & 1 & 7 & 68 & 77 & $-1.86$ \\
\hline
Salesforce/SFR-Embedding-Mistral & float16 & 306 & 81 & 3 & 4 & 6 & 77 & 83 & $-1.29$ \\
\hline
\end{tabular}}
\end{table}

The official scores of the other seven follow two conventions. BidirLM-Omni-2.5B-Embedding matches raw vectors on every task. GeoEmbedding matches unit-length vectors on every task, to within 0.04 points, although release 2.28.6 returns its vectors at a mean length of 285 on Banking77. Four models mix the two conventions. For SFR-Embedding-Mistral, the Banking77 and TweetSentimentExtraction scores imported from the model card match raw vectors to within 0.04 points. Its benchmark-run scores on MassiveIntent, MassiveScenario, MTOPDomain and AmazonCounterfactual match unit-length vectors to within 0.02 points and lie 0.5 to 3.4 points below the raw scores. SFR-Embedding-2\_R and Linq-Embed-Mistral show a similar split between imported and benchmark-run scores, and in Giga-Embeddings-instruct the split falls between two benchmark releases. For the two Salesforce models and Linq-Embed-Mistral the source code explains it: the benchmark's loader for these models when the scores were added normalised the vectors, and the loader in release 2.28.6 does not. Two imported ToxicConversations scores, of SFR-Embedding-Mistral and Linq-Embed-Mistral, match neither length, and stella\_en\_1.5B\_v5 shows the split less clearly: Banking77 matches raw vectors only, ToxicConversations and AmazonCounterfactual match unit-length vectors only, two tasks match both and two match neither.

The choice of convention changes the rank of these models. With all seven scores computed from raw vectors, GeoEmbedding would rank 39th; its official rank, and its rank at unit length, is 25th. SFR-Embedding-2\_R would rank 15th with raw and 23rd with unit-length vectors, and BidirLM-Omni-2.5B-Embedding 68th and 77th. The standardised probe behaves as it did on the smaller models: multiplying the vectors of the ten models by ten changes its task scores by at most 0.02 points, against up to 5.0 for the official probe.

One of the 37 models in the primary analysis has the same mixture. For bekko-static-embedding-v1, the official scores on MassiveIntent, ToxicConversations and AmazonCounterfactual equal the unit-length scores, while the other four match raw vectors to within 0.03 points. The delta correction adds to those three scores a change they already contain. With the three left as they are, 696 model pairs swap order, $\tau_b$ is 0.957 and the largest move is 56 places; bekko-static-embedding-v1 moves from rank 194 to 181 instead of 167, and 30 models still fall and 7 rise. No other re-scored model shows the pattern.

Among models that normalise their output, the two conventions separate by the source of the score. Scores that the benchmark ran itself lie within half a point of the unit-length scores computed here in 430 of 450 cells, counted over the models encoded for Section~\ref{sec:results:ranking} without the benchmark's random baseline, which does not normalise. Of the 89 cells imported from model cards, which belong to 28 models, only 10 do so, and the imported scores are a median of 3.4 points higher than the unit-length ones. These 28 models were run again with the final \texttt{Normalize} module removed. Without it, 42 of the imported scores lie within half a point of the recomputed ones, among them 36 of the 38 that BGE, GTE and GIST models report on tasks other than ToxicConversations. The evaluation scripts published with BGE and E5 switch normalisation off for classification \citep{flagembedding2024eval,microsoft2024e5eval}. A further 39 imported scores match neither run, 19 of them on ToxicConversations. The benchmark changed that task after many of these cards were written: release 1.2.0 drew 32 training texts per class and scored all 50{,}000 test texts, where release 2.28.6 draws 16 and scores 2{,}048. Run with the earlier setting and without the \texttt{Normalize} module, the ten BGE, GTE and GIST models among the 28 that have an imported ToxicConversations score all reproduce it to within 0.25 points. That leaves 29 scores not reproduced. Nine of them are on ToxicConversations, where e5-small, the only one of these models also run with the earlier setting, comes within 0.73 points.

\subsection{A scale-invariant probe}\label{sec:results:fix}
\begin{figure}[!htbp]
\centering
\includegraphics[width=0.8\textwidth]{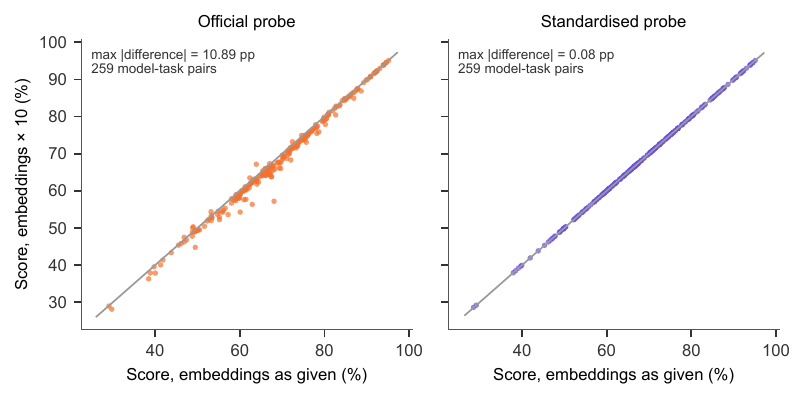}
\caption{Task scores at native length (horizontal axis) against scores after multiplying the same vectors by ten (vertical axis), for the official probe and the standardised probe. Each point is one model on one task; points on the diagonal are unaffected by the rescaling.}
\label{fig:invariance}
\end{figure}

Standardising each feature on the training draw before the fit (Section~\ref{sec:method:fix}) was run on the same cached vectors as the official probe, at native length and after multiplying the vectors by ten. On all \fixNinv{} re-scored models, the factor of ten changes the standardised probe's task scores by at most \fixStdMax{} points. The standardised features are identical up to rounding at both scales, so the residual is attributed to single-precision arithmetic and the solver's 100-iteration cap. The official probe on the same vectors moves by a median of \fixDefMedAbs{} points and by up to \fixDefMax{} points (Figure~\ref{fig:invariance}).

Under the few-shot protocol the standardised probe scores slightly lower than the official one (Table~\ref{tab:fix}). Standardising also changes the effective penalty and the relative weight of each dimension, so the figures below are the difference between two probes rather than the price of invariance alone. Against the official probe at native length, the standardised probe lowers the seven-task mean by a median of \fixCost{} points; \fixNbelow{} of \fixN{} models score lower, and the change ranges from $\fixCostLo$ to $+\fixCostHi$ points. The loss is spread across all seven tasks, with no task losing more than one point at the median. Against the unit-length footing, the standardised probe is \fixVsUnit{} points higher at the median. Among the 37 re-scored models only, and therefore not comparable with the 254-model values of Section~\ref{sec:results:ranking}, Kendall's $\tau_b$ between the orderings is \fixTauSN{} for standardised against native, \fixTauSU{} for standardised against unit length, and \fixTauNU{} for native against unit length. The probe with $C$ chosen by cross-validation, run on the \cvN{} most downloaded re-scored models, does not reach the same invariance: multiplying the vectors by ten changes its task scores by a median of \cvInvMed{} points and by up to \cvInvMax{} points. The largest changes are on ToxicConversations (up to \cvToxMax{} points), while Banking77 changes by at most \cvBankMax{}; the cause was not diagnosed. Over the 56 model-task cells, its scores differ from the official probe re-scored at native length by a median of $\cvMed$ points (range $\cvLo$ to $+\cvHi$); the eight models were chosen by download count, and one of them does not reproduce its published scores.

\begin{table}[!htbp]
\centering
\caption{Score change from replacing the official probe by the standardised probe, both at native vector length, on the \fixN{} re-scored English models. Median change over models in percentage points; Lower: models whose score falls.}
\label{tab:fix}
\small
\begin{tabular}{|l|c|c|}
\hline
Task & Median (pp) & Lower \\
\hline
Banking77 & \fixPTBanking & \fixPTnBanking \\
\hline
MTOPDomain & \fixPTMTOPDomain & \fixPTnMTOPDomain \\
\hline
MassiveIntent & \fixPTMassiveIntent & \fixPTnMassiveIntent \\
\hline
MassiveScenario & \fixPTMassiveScenario & \fixPTnMassiveScenario \\
\hline
ToxicConversations & \fixPTToxicConversations & \fixPTnToxicConversations \\
\hline
TweetSentimentExtraction & \fixPTTweetSentimentExtraction & \fixPTnTweetSentimentExtraction \\
\hline
AmazonCounterfactual & \fixPTAmazonCounterfactual & \fixPTnAmazonCounterfactual \\
\hline
Seven-task mean & $-$\fixCost & \fixNbelow/\fixN \\
\hline
\end{tabular}
\end{table}

\subsection{A second task suite: Polish}\label{sec:results:polish}
The dated plan specified the Polish analysis before any Polish result existed, and it was analysed with the same footing, the same delta correction and the same rank statistics, applied to the \plPop{} models with official scores on all seven MTEB(pol, v1) classification tasks. The plan selected the 32 Polish models flagged as unnormalised that have at most 600 million parameters and load without repository code. Of these, \nRescPL{} were re-scored; the other \plUnitLike{} returned unit-length vectors when measured and keep their official scores. Of the \nRescPL{}, \plOverlap{} were also re-scored in English, so the analysis is repeated on another task suite and population rather than on new models. Reproduction is weaker than in English: \plRepro\% of task scores lie within half a point of the official value, which \plReproRule{} the 80\% the plan required before rank numbers are read as confirmatory; \plAnyOff{} models differ by more than half a point on at least one task and \plAllOff{} on every task. The Polish rank numbers below are therefore supportive evidence only.

At unit length the seven-task mean of the re-scored models changes by a median of $\plMedChange$ points. Against the official ranking, Kendall's $\tau_b$ is \plTau{}, an effect the plan's thresholds class as \plBand{}: \plSwaps{} of \plPairs{} model pairs swap order, \plRobust{} of them robust (Table~\ref{tab:polish}). All \plOwn{} re-scored models change rank, \plOwnHalf{} of them after a change of at least half a point in their own score, and \plPassed{} more are passed; \plDown{} re-scored models fall and \plUp{} rise, the largest move being \plMaxMove{} places (Figure~\ref{fig:polish}). With direct substitution of the unit-length scores, $\tau_b$ is \plDirectTau{} with \plDirectSwaps{} swaps. With the \plAnyOff{} models that differ from their official scores on any task kept at those scores, \plxN{} re-scored models remain and $\tau_b$ is \plxTau{}, with \plxSwaps{} swaps (\plxRobust{} stable) and a largest move of \plxMax{} places.

\begin{table}[!htbp]
\centering
\caption{Agreement between the official MTEB(pol, v1) classification ranking of \plPop{} models and the ranking with the re-scored unnormalised models at unit length (mean of seven tasks, delta-corrected).}
\label{tab:polish}
\small
\begin{tabular}{|l|c|}
\hline
Quantity & Value \\
\hline
Re-scored models & \nRescPL \\
\hline
Kendall's $\tau_b$ & \plTau \\
\hline
Swapped pairs (of \plPairs) & \plSwaps \\
\hline
Robust swaps & \plRobust \\
\hline
Moved by own score / passed & \plOwn{} / \plPassed \\
\hline
Re-scored models falling / rising & \plDown{} / \plUp \\
\hline
Largest move (places) & \plMaxMove \\
\hline
$\tau_b$ with direct substitution & \plDirectTau \\
\hline
\end{tabular}
\end{table}

\subsection{Discussion}\label{sec:results:discussion}
An embedding model and the probe trained on it act as one learning system, with a regularisation strength that depends on the model's output length. For a model that normalises its outputs, a score run with the benchmark measures how well a fixed-penalty linear probe separates its embeddings at unit length. An unnormalised model is measured at a penalty set by its output length, and the 37 models re-scored here show that this second factor is large enough to move a model by dozens of places. Both groups contain official scores computed at the other length (Section~\ref{sec:results:large}). The direction of the shift is not fixed. On tasks with many classes and eight examples per class, scores are higher at native length, and on Banking77 that holds for every one of the 37 models; on TweetSentimentExtraction, with three classes and 32 examples per class, the same models do better at unit length. Four of the seven tasks in the primary analysis draw eight examples per class from 11 to 77 classes, and 30 of the 37 models move down once their vectors are put on the common footing; the six static word-embedding models in the set move up, which the length mechanism alone does not explain, and one other model gains a single place.

Moving from native to unit length changes two things at once: the overall scale of a model's vectors, and the spread of lengths between individual texts, which normalisation removes. The scale sweep separates the first from the second. It starts from unit vectors, so the per-text lengths are already equal, and multiplies all of them by one factor; the seven-task mean still moves by a median of 2.44 points at $\times 10$ and 3.28 points at $\times 0.1$. Global scale alone is therefore enough to produce changes of the size seen in the ranking; how much of the native-to-unit change comes from removing per-text length differences is not measured separately. Per-text length can carry information of its own \citep{oyama2023norm}, and normalisation discards it, so unit length is used here only as a common footing for comparison.

Native length does not explain the change (Spearman $\rhoNS$ without the six static models). Two models with the same mean length can sit at different points on the probe's regularisation path if their class-dependent directions occupy different fractions of that length, and embedding spaces differ widely in how much of the vector is a shared, class-independent component \citep{ethayarajh2019contextual,godey2024anisotropy}. If that reading is right, a model's position under the fixed-penalty probe depends on its geometry in a way that a single number such as the mean norm does not capture, and a correction based on reported norms alone would be incomplete; the only evidence here is the absence of a correlation with native length.

Putting all models at one length removes the difference in effective penalty between them, but it does not settle which penalty the comparison should use: when every model's vectors are shrunk to one tenth of unit length, many re-scored models change rank in the opposite direction (Table~\ref{tab:altfoot}).

For the benchmark, one candidate change is to standardise features inside the probe, which removes the dependence on global scale; on the re-scored models its scores differ from the official probe's by a median of $-$\fixCost{} points (Section~\ref{sec:results:fix}). Tuning the penalty by cross-validation also absorbs global scale in principle, but on \cvN{} models multiplying the vectors by ten still changes the cross-validated probe's scores by up to \cvInvMax{} points (Section~\ref{sec:results:fix}). Storing with each result whether the vectors were normalised would show which of the two conventions of Section~\ref{sec:results:large} a score follows. Until the probe changes, a user comparing models on the classification column can check whether each model normalises its outputs; the configuration answers this for most open models, while custom loaders and models served through an interface need the length of their vectors measured. For few-shot use and models of up to 600 million parameters like those re-scored here, differences between a normalised and an unnormalised model of a few points, or of a few dozen places in the middle of the classification ranking, are within the range that output length alone produced in this study. With many more training examples per class the probe depends less on its penalty, so the effect is expected to shrink there, which was not tested.

\section{Conclusion}\label{sec:conclusion}
MTEB scores classification with a logistic-regression probe whose penalty is fixed, and released embedding models differ in output length by more than an order of magnitude. When 37 unnormalised English models are re-scored through the benchmark's own pipeline at unit length, their task scores move by several points, in a direction that depends on the task; Banking77 falls for every model and TweetSentimentExtraction rises for 35 of 37. In the seven-task classification ranking of 254 models, Kendall's $\tau_b$ is 0.956 and 710 model pairs swap order, 546 of them stable under resampling; 30 of the 37 models fall and seven rise, six of them static word-embedding models. An exploratory run of ten larger models shows that the official scores do not share one convention: in at least four of the ten, some scores match raw vectors and others unit-length vectors. With the three models that do not reproduce their official scores kept at those scores, $\tau_b$ is 0.964. A second implementation reproduces $\tau_b$ and the 710 swapped pairs exactly, and the Polish task suite, with \nRescPL{} re-scored models, points the same way on weaker evidence. Within a subset of \altN{} models, the sign of these rank changes holds for \altSameTen{} of the \altRes{} models at ten times unit length but for only \altSameTenth{} at one tenth of it. Standardising features before the probe removes the dependence on global scale, though not on per-text length. Among the models re-scored here, a classification score on the leaderboard is a joint property of a model's embeddings and the length at which they arrive. The scaling identity is not specific to text: any ranking of frozen networks by a fixed-penalty linear probe on raw features can be checked in the same way, by re-scoring the same vectors at a common length.

\subsection{Limitations and future work}\label{sec:conclusion:limits}
The primary analysis excludes models above 600 million parameters, among them \taTopSeventysevenBig{} of the \taTopSeventysevenUn{} unnormalised models in the official top 77, including several high-ranked 7-billion-parameter models. Six smaller English models that require executing repository code, and four that failed to load with the installed library versions, were also left out. The effect on the ranking is therefore measured on a selected subset of the unnormalised models, none of them in the official top 77, and the excluded models could move it in either direction. The ten larger models of Section~\ref{sec:results:large} were run in half precision with one exception, were not part of the dated plan and are not merged into the ranking. Matching their official scores to one of the two lengths was decided after the scores were seen, and three of the ten match neither on at least six of the seven tasks. Apart from these ten, only the \altNorm{} normalised models encoded for Section~\ref{sec:results:ranking} had official scores compared with a run at known length without being re-scored, and that comparison, too, was made after the scores were seen.

For 87 of the 254 models, at least one of the seven official scores was reported by the model's authors on its model card and imported into the results repository. Without these models, 2.5\% of pairs swap order and Kendall's $\tau_b$ is 0.950. The primary ranking leaves imported scores of normalised models as they are, although many were computed from raw vectors (Section~\ref{sec:results:large}). When the 89 imported scores of the 28 models examined there are replaced by unit-length scores, 983 pairs swap order instead of 710, $\tau_b$ is 0.939, and 30 of the 37 re-scored models still fall while seven rise. Part of that difference comes from the changed ToxicConversations task: with its 21 imported scores left in place, 896 pairs swap and $\tau_b$ is 0.944, and again 30 models fall and seven rise. Of the other 59 models with imported scores, six are among the 37 and 53 were not run.

IMDb was re-scored for only four models, because its long reviews account for 95\% of the test tokens of the eight English tasks. The primary analysis averages the other seven tasks, and the secondary analysis keeps IMDb at its official values, which treats every re-scored model as unchanged on that task. Three re-scored models do not reproduce their official scores on any task, for reasons this study could not establish; the sensitivity analysis that keeps them at their official scores gives $\tau_b = 0.964$. Five more task scores, spread over four models, lie 2.7 to 7.5 points below their official values; two of them equal the unit-length score (Section~\ref{sec:results:large}). The delta correction of Eq.~\eqref{eq:delta} assumes that such an offset adds to the effect of rescaling rather than interacting with it. That assumption, which also carries the three non-reproducing models, was not tested.

The study covers the classification category under the benchmark's few-shot protocol and one library version (scikit-learn 1.10.0, mteb 2.28.6). Other categories were not examined. The number of embedding dimensions, which also affects how strongly a fixed penalty acts, was not varied. The clustering and pair-classification scores do not depend on a common scale factor but can change when each vector is divided by its own length; \emph{classification} here means only the single-label logistic-regression probe. Iteration counts and convergence of the probe were not recorded, so the share of the effect due to stopping the solver early, rather than to the penalty itself, is not quantified. The headline $\tau_b$ compares seven-task means, not the published eight-task column, for which the secondary analysis gives 0.967. Closed models served through an interface could not be audited. Errors in the audit can only make the study understate the effect: a model wrongly labelled normalised is never re-scored, while a model wrongly labelled unnormalised is caught by the length measurement, as happened for two models. The standardised probe was evaluated for invariance and for its effect on the re-scored models; its ranking of the full population was not computed, and invariance to scale does not make its ranking more valid, since no ground-truth ranking exists. The check at two other common lengths ($\times 0.1$ and $\times 10$ of unit length) covers \altNorm{} normalised models, not every normalised model in the ranking, so it compares rankings within a subset rather than across all 254 models, and because every model is rescaled at those lengths its $\tau_b$ values are not comparable with the 254-model figures, and the normalised models in it reproduce their official scores in \altNormRepro\% of cells but in only \altNormReproBank\% on Banking77; the pre-specified requirement that the direction of rank changes hold at both lengths is not met at one tenth of unit length. Cross-validated tuning of the penalty was run on \cvN{} models only. Only the classification column is examined: the overall MTEB average, which mixes many task types, and downstream retrieval quality are outside the study. Adopting the standardised probe on the benchmark would require re-scoring every model, which is a task for the maintainers.

\section*{Data and code availability}
The official scores are taken from the public MTEB results repository (\url{https://github.com/embeddings-benchmark/results}), and all task datasets are the public versions loaded by the \texttt{mteb} package (release 2.28.6). The code is publicly available on GitHub at \url{https://github.com/researchbackup27-sudo/mteb-probe-scale} under the MIT license. It contains the scripts that audit normalisation, re-score models, run the standardised-probe and cross-validated-probe arms and the second implementation, and produce the results tables, the data figures and the numbers quoted in the text; a reference implementation of the methods with a demonstration script that runs them end to end on synthetic embeddings; the saved per-draw scores of every re-scored English and Polish model; the task scores of the 28 models run without their \texttt{Normalize} module; and the per-draw scores of the eleven run on ToxicConversations with the setting of release 1.2.0. The embedding cache is not part of the release, so re-encoding the models with \texttt{rescore.py}, \texttt{rescore\_raw.py} or \texttt{toxic\_old\_setting.py} is needed to rerun the encoding steps.

\section*{Acknowledgements}
The authors thank Xiaoyuan Wang, who pointed out on the benchmark's issue tracker that many model-card scores were computed without normalisation, and who traced the ToxicConversations mismatch to the change in the task.

\section*{Declaration of competing interest}
The authors declare that they have no known competing financial interests or personal relationships that could have appeared to influence the work reported in this paper.

\section*{Author contributions}
\textbf{Miit Daga:} Conceptualization, Methodology, Software, Validation, Formal analysis, Investigation, Data curation, Visualization, Writing -- original draft. \textbf{Swarna Priya Ramu:} Conceptualization, Validation, Writing -- review \& editing, Supervision, Project administration.

\appendix
\setcounter{figure}{0}
\renewcommand{\thefigure}{A.\arabic{figure}}
\setcounter{table}{0}
\renewcommand{\thetable}{A.\arabic{table}}
\section{Supplementary results}\label{app:results}
This appendix lists the per-model results behind the ranking analysis of Section~\ref{sec:results:ranking} and the relation between native vector length and score change discussed in Section~\ref{sec:results:scores}.

\begin{figure}[!htbp]
\centering
\includegraphics[width=0.6\textwidth]{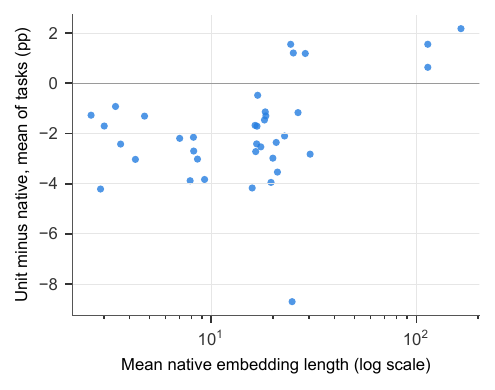}
\caption{Mean native vector length (logarithmic axis) against the change in the seven-task mean score at unit length for the 37 re-scored English models. Spearman's correlation is \rhoAll{} ($\rhoNS$ without the six static models).}
\label{fig:normchange}
\end{figure}

\begin{figure}[!htbp]
\centering
\includegraphics[width=0.6\textwidth]{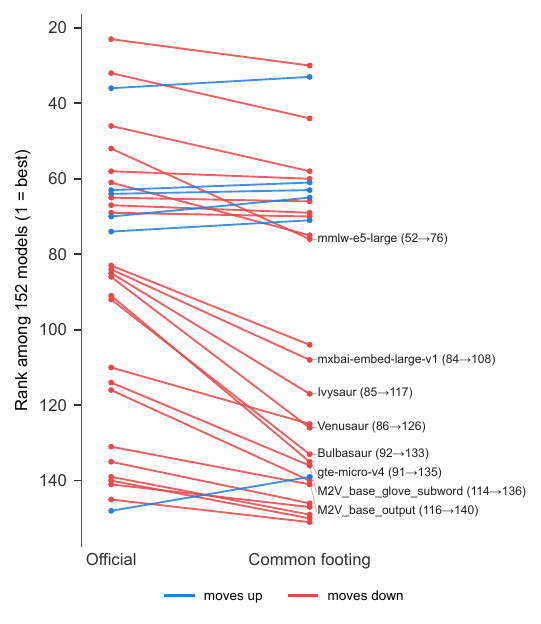}
\caption{Official rank (left) and rank at unit length (right) of the re-scored Polish models among the \plPop{} models of MTEB(pol, v1).}
\label{fig:polish}
\end{figure}

Table~\ref{tab:allmodels} gives, for each of the 37 re-scored English models, the mean native vector length, the official and common-footing ranks among the 254 models under the primary definition, and the change in the seven-task mean score. Figure~\ref{fig:normchange} plots the last quantity against native length, and Figure~\ref{fig:polish} plots the Polish rank changes of Section~\ref{sec:results:polish}.

\begin{table}[!htbp]
\centering
\caption{The 37 re-scored English models, ordered by official rank among 254 models (primary definition: mean of seven tasks, delta-corrected). Norm: mean $\ell_2$ length of the native vectors over the evaluated texts, averaged across tasks. Rank change: positive values mean the model falls at unit length. Score change: unit minus native, mean of the seven tasks, in percentage points. $^{\dagger}$Model that does not reproduce its official scores (Section~\ref{sec:results:repro}).}
\label{tab:allmodels}
\resizebox{\textwidth}{!}{%
\begin{tabular}{|l|c|c|c|c|c|}
\hline
Model & Norm & Official rank & Rank at unit length & Rank change & Score change (pp) \\
\hline
\texttt{prdev/mini-gte} & 16.8 & 78 & 81 & $+3$ & $-0.48$ \\
\hline
\texttt{llmrails/ember-v1} & 18.3 & 82 & 94 & $+12$ & $-1.14$ \\
\hline
\texttt{sdadas/mmlw-roberta-large}$^{\dagger}$ & 19.6 & 84 & 136 & $+52$ & $-3.95$ \\
\hline
\texttt{sdadas/mmlw-e5-large} & 20.0 & 87 & 122 & $+35$ & $-2.98$ \\
\hline
\texttt{mixedbread-ai/mxbai-embed-large-v1} & 18.2 & 97 & 109 & $+12$ & $-1.46$ \\
\hline
\texttt{WhereIsAI/UAE-Large-V1} & 18.5 & 99 & 106 & $+7$ & $-1.30$ \\
\hline
\texttt{sdadas/mmlw-e5-base} & 16.5 & 103 & 135 & $+32$ & $-2.72$ \\
\hline
\texttt{mixedbread-ai/mxbai-embed-2d-large-v1} & 16.6 & 104 & 129 & $+25$ & $-2.41$ \\
\hline
\texttt{sdadas/mmlw-roberta-base}$^{\dagger}$ & 15.8 & 107 & 163 & $+56$ & $-4.17$ \\
\hline
\texttt{sdadas/mmlw-e5-small} & 9.3 & 121 & 178 & $+57$ & $-3.83$ \\
\hline
\texttt{MongoDB/mdbr-leaf-mt} & 16.7 & 127 & 148 & $+21$ & $-1.71$ \\
\hline
\texttt{ManiacLabs/miniac-embed} & 16.4 & 130 & 159 & $+29$ & $-1.68$ \\
\hline
\texttt{Omartificial-Intelligence-Space/Arabic-all-nli-triplet-Matryoshka} & 3.4 & 141 & 154 & $+13$ & $-0.92$ \\
\hline
\texttt{Mihaiii/Ivysaur} & 8.2 & 147 & 177 & $+30$ & $-2.15$ \\
\hline
\texttt{sentence-transformers/paraphrase-multilingual-mpnet-base-v2} & 3.0 & 148 & 169 & $+21$ & $-1.70$ \\
\hline
\texttt{deepfile/embedder-100p} & 2.6 & 153 & 168 & $+15$ & $-1.27$ \\
\hline
\texttt{Mihaiii/gte-micro-v4} & 8.6 & 160 & 187 & $+27$ & $-3.02$ \\
\hline
\texttt{Mihaiii/Bulbasaur} & 8.2 & 164 & 183 & $+19$ & $-2.70$ \\
\hline
\texttt{Mihaiii/Venusaur} & 7.0 & 173 & 189 & $+16$ & $-2.19$ \\
\hline
\texttt{ibm-granite/granite-embedding-english-r2} & 30.3 & 174 & 197 & $+23$ & $-2.82$ \\
\hline
\texttt{Omartificial-Intelligence-Space/Arabic-MiniLM-L12-v2-all-nli-triplet}$^{\dagger}$ & 4.3 & 184 & 215 & $+31$ & $-3.03$ \\
\hline
\texttt{sentence-transformers/paraphrase-multilingual-MiniLM-L12-v2} & 4.7 & 187 & 198 & $+11$ & $-1.31$ \\
\hline
\texttt{omarelshehy/arabic-english-sts-matryoshka} & 26.5 & 188 & 196 & $+8$ & $-1.17$ \\
\hline
\texttt{Gameselo/STS-multilingual-mpnet-base-v2} & 3.6 & 191 & 218 & $+27$ & $-2.42$ \\
\hline
\texttt{hotchpotch/bekko-static-embedding-v1} & 165.0 & 194 & 167 & $-27$ & $+2.18$ \\
\hline
\texttt{ibm-granite/granite-embedding-small-english-r2} & 17.4 & 201 & 225 & $+24$ & $-2.53$ \\
\hline
\texttt{minishlab/M2V\_base\_output} & 25.1 & 220 & 207 & $-13$ & $+1.21$ \\
\hline
\texttt{minishlab/M2V\_base\_glove} & 24.4 & 221 & 204 & $-17$ & $+1.56$ \\
\hline
\texttt{minishlab/M2V\_base\_glove\_subword} & 28.7 & 222 & 211 & $-11$ & $+1.19$ \\
\hline
\texttt{sentence-transformers/static-similarity-mrl-multilingual-v1} & 113.7 & 225 & 209 & $-16$ & $+1.56$ \\
\hline
\texttt{sentence-transformers/static-retrieval-mrl-en-v1} & 113.8 & 230 & 229 & $-1$ & $+0.64$ \\
\hline
\texttt{Omartificial-Intelligence-Space/Marbert-all-nli-triplet-Matryoshka} & 7.9 & 238 & 242 & $+4$ & $-3.88$ \\
\hline
\texttt{consciousAI/cai-lunaris-text-embeddings} & 22.8 & 239 & 240 & $+1$ & $-2.10$ \\
\hline
\texttt{Omartificial-Intelligence-Space/Arabic-mpnet-base-all-nli-triplet} & 2.9 & 242 & 244 & $+2$ & $-4.21$ \\
\hline
\texttt{silma-ai/silma-embeddding-matryoshka-v0.1} & 20.7 & 244 & 243 & $-1$ & $-2.36$ \\
\hline
\texttt{Omartificial-Intelligence-Space/Arabert-all-nli-triplet-Matryoshka} & 21.0 & 246 & 249 & $+3$ & $-3.54$ \\
\hline
\texttt{malenia1/ternary-weight-embedding} & 24.8 & 250 & 253 & $+3$ & $-8.70$ \\
\hline
\end{tabular}}
\end{table}

\providecommand{\DOIprefix}{}\renewcommand{\DOIprefix}{}
\providecommand{\doi}[1]{}\renewcommand{\doi}[1]{\url{https://doi.org/#1}}
\bibliographystyle{unsrtnat}
\bibliography{references}

\begin{thebibliography}{30}
\providecommand{\natexlab}[1]{#1}
\providecommand{\url}[1]{\texttt{#1}}
\expandafter\ifx\csname urlstyle\endcsname\relax
  \providecommand{\doi}[1]{doi: #1}\else
  \providecommand{\doi}{doi: \begingroup \urlstyle{rm}\Url}\fi

\bibitem[Muennighoff et~al.(2023)Muennighoff, Tazi, Magne, and
  Reimers]{muennighoff2023mteb}
Niklas Muennighoff, Nouamane Tazi, Lo{\"\i}c Magne, and Nils Reimers.
\newblock {MTEB}: Massive text embedding benchmark.
\newblock In \emph{Proceedings of the 17th Conference of the European Chapter
  of the Association for Computational Linguistics}, pages 2014--2037, 2023.
\newblock \doi{10.18653/v1/2023.eacl-main.148}.

\bibitem[Enevoldsen et~al.(2025)Enevoldsen, Chung, Kerboua, Kardos, Mathur,
  Stap, Gala, Siblini, Krzemi{\'n}ski, Winata, Sturua, Utpala, Ciancone,
  Schaeffer, Misra, Dhakal, Rystr{\o}m, Solomatin, {\c{C}}a{\u{g}}atan, Kundu,
  Bernstorff, Xiao, Sukhlecha, Pahwa, Po{\'s}wiata, GV, Ashraf, Auras,
  Pl{\"u}ster, Harries, Magne, Mohr, Zhu, Gisserot-Boukhlef, Aarsen, Kostkan,
  Wojtasik, Lee, Suppa, Zhang, Rocca, Hamdy, Michail, Yang, Faysse, Vatolin,
  Thakur, Dey, Vasani, Chitale, Tedeschi, Tai, Snegirev, Hendriksen,
  G{\"u}nther, Xia, Shi, L{\`u}, Clive, Krishnakumar, Maksimova, Wehrli,
  Tikhonova, Panchal, Abramov, Ostendorff, Liu, Clematide, Miranda, Fenogenova,
  Song, Bin~Safi, Li, Borghini, Cassano, Hansen, Hooker, Xiao, Adlakha, Weller,
  Reddy, and Muennighoff]{enevoldsen2025mmteb}
Kenneth Enevoldsen, Isaac Chung, Imene Kerboua, M{\'a}rton Kardos, Ashwin
  Mathur, David Stap, Jay Gala, Wissam Siblini, Dominik Krzemi{\'n}ski,
  Genta~Indra Winata, Saba Sturua, Saiteja Utpala, Mathieu Ciancone, Marion
  Schaeffer, Diganta Misra, Shreeya Dhakal, Jonathan Rystr{\o}m, Roman
  Solomatin, {\"O}mer {\c{C}}a{\u{g}}atan, Akash Kundu, Martin Bernstorff,
  Shitao Xiao, Akshita Sukhlecha, Bhavish Pahwa, Rafa{\l} Po{\'s}wiata,
  Kranthi~Kiran GV, Shawon Ashraf, Daniel Auras, Bj{\"o}rn Pl{\"u}ster,
  Jan~Philipp Harries, Lo{\"\i}c Magne, Isabelle Mohr, Dawei Zhu, Hippolyte
  Gisserot-Boukhlef, Tom Aarsen, Jan Kostkan, Konrad Wojtasik, Taemin Lee,
  Marek Suppa, Crystina Zhang, Roberta Rocca, Mohammed Hamdy, Andrianos
  Michail, John Yang, Manuel Faysse, Aleksei Vatolin, Nandan Thakur, Manan Dey,
  Dipam Vasani, Pranjal Chitale, Simone Tedeschi, Nguyen Tai, Artem Snegirev,
  Mariya Hendriksen, Michael G{\"u}nther, Mengzhou Xia, Weijia Shi, Xing~Han
  L{\`u}, Jordan Clive, Gayatri Krishnakumar, Anna Maksimova, Silvan Wehrli,
  Maria Tikhonova, Henil Panchal, Aleksandr Abramov, Malte Ostendorff, Zheng
  Liu, Simon Clematide, Lester James~V. Miranda, Alena Fenogenova, Guangyu
  Song, Ruqiya Bin~Safi, Wen-Ding Li, Alessia Borghini, Federico Cassano, Lasse
  Hansen, Sara Hooker, Chenghao Xiao, Vaibhav Adlakha, Orion Weller, Siva
  Reddy, and Niklas Muennighoff.
\newblock {MMTEB}: Massive multilingual text embedding benchmark.
\newblock In \emph{The Thirteenth International Conference on Learning
  Representations}, pages 101715--101771, 2025.

\bibitem[Pedregosa et~al.(2011)Pedregosa, Varoquaux, Gramfort, Michel, Thirion,
  Grisel, Blondel, Prettenhofer, Weiss, Dubourg, Vanderplas, Passos,
  Cournapeau, Brucher, Perrot, and Duchesnay]{pedregosa2011scikit}
Fabian Pedregosa, Ga{\"e}l Varoquaux, Alexandre Gramfort, Vincent Michel,
  Bertrand Thirion, Olivier Grisel, Mathieu Blondel, Peter Prettenhofer, Ron
  Weiss, Vincent Dubourg, Jake Vanderplas, Alexandre Passos, David Cournapeau,
  Matthieu Brucher, Matthieu Perrot, and {\'E}douard Duchesnay.
\newblock Scikit-learn: Machine learning in {P}ython.
\newblock \emph{J. Mach. Learn. Res.}, 12:\penalty0 2825--2830, 2011.

\bibitem[Kolesnikov et~al.(2019)Kolesnikov, Zhai, and
  Beyer]{kolesnikov2019revisiting}
Alexander Kolesnikov, Xiaohua Zhai, and Lucas Beyer.
\newblock Revisiting self-supervised visual representation learning.
\newblock In \emph{2019 IEEE/CVF Conference on Computer Vision and Pattern
  Recognition (CVPR)}, pages 1920--1929. IEEE, 2019.
\newblock \doi{10.1109/cvpr.2019.00202}.

\bibitem[Po{\'s}wiata et~al.(2026)Po{\'s}wiata, Dadas, and
  Pere{\l}kiewicz]{poswiata2026plmteb}
Rafa{\l} Po{\'s}wiata, S{\l}awomir Dadas, and Micha{\l}~Wiktor Pere{\l}kiewicz.
\newblock {PL-MTEB}: {P}olish massive text embedding benchmark.
\newblock In \emph{Findings of the Association for Computational Linguistics:
  ACL 2026}, pages 35601--35619. Association for Computational Linguistics,
  2026.
\newblock \doi{10.18653/v1/2026.findings-acl.1773}.

\bibitem[Conneau and Kiela(2018)]{conneau2018senteval}
Alexis Conneau and Douwe Kiela.
\newblock {SentEval}: An evaluation toolkit for universal sentence
  representations.
\newblock In \emph{Proceedings of the Eleventh International Conference on
  Language Resources and Evaluation (LREC 2018)}. European Language Resources
  Association (ELRA), 2018.

\bibitem[Hewitt and Liang(2019)]{hewitt2019designing}
John Hewitt and Percy Liang.
\newblock Designing and interpreting probes with control tasks.
\newblock In \emph{Proceedings of the 2019 Conference on Empirical Methods in
  Natural Language Processing and the 9th International Joint Conference on
  Natural Language Processing (EMNLP-IJCNLP)}, pages 2733--2743. Association
  for Computational Linguistics, 2019.
\newblock \doi{10.18653/v1/d19-1275}.

\bibitem[Ethayarajh(2019)]{ethayarajh2019contextual}
Kawin Ethayarajh.
\newblock How contextual are contextualized word representations? {C}omparing
  the geometry of {BERT}, {ELMo}, and {GPT}-2 embeddings.
\newblock In \emph{Proceedings of the 2019 Conference on Empirical Methods in
  Natural Language Processing and the 9th International Joint Conference on
  Natural Language Processing (EMNLP-IJCNLP)}, pages 55--65, 2019.
\newblock \doi{10.18653/v1/D19-1006}.

\bibitem[Alzahrani et~al.(2024)Alzahrani, Alyahya, Alnumay, AlRashed, Alsubaie,
  Almushayqih, Mirza, Alotaibi, Al-Twairesh, Alowisheq, Bari, and
  Khan]{alzahrani2024benchmarks}
Norah Alzahrani, Hisham Alyahya, Yazeed Alnumay, Sultan AlRashed, Shaykhah
  Alsubaie, Yousef Almushayqih, Faisal Mirza, Nouf Alotaibi, Nora Al-Twairesh,
  Areeb Alowisheq, M~Saiful Bari, and Haidar Khan.
\newblock When benchmarks are targets: Revealing the sensitivity of large
  language model leaderboards.
\newblock In \emph{Proceedings of the 62nd Annual Meeting of the Association
  for Computational Linguistics (Volume 1: Long Papers)}, pages 13787--13805.
  Association for Computational Linguistics, 2024.
\newblock \doi{10.18653/v1/2024.acl-long.744}.

\bibitem[Rastogi(2026)]{rastogi2026reliability}
Archit Rastogi.
\newblock A reliability audit of aggregated {MTEB} scores: Coverage asymmetry
  and language-specific rank inversions across 17 languages.
\newblock In Yue Zhang, Ruifeng Xu, Ayu Purwarianti, Tong Rong, and Jun Suzuki,
  editors, \emph{Proceedings of the 15th International Joint Conference on
  Natural Language Processing and the 5th Conference of the {A}sia-Pacific
  Chapter of the {A}ssociation for {C}omputational {L}inguistics (Volume 2:
  Short Papers)}, pages 398--429, Hengqin, China, November 2026. Association
  for Computational Linguistics.
\newblock \doi{10.18653/2026.aacl-short.28}.

\bibitem[Snegirev et~al.(2025)Snegirev, Tikhonova, Maksimova, Fenogenova, and
  Abramov]{snegirev2025rumteb}
Artem Snegirev, Maria Tikhonova, Anna Maksimova, Alena Fenogenova, and
  Aleksandr Abramov.
\newblock The {R}ussian-focused embedders' exploration: {ruMTEB} benchmark and
  {R}ussian embedding model design.
\newblock In \emph{Proceedings of the 2025 Conference of the Nations of the
  Americas Chapter of the Association for Computational Linguistics: Human
  Language Technologies (Volume 1: Long Papers)}, pages 236--254. Association
  for Computational Linguistics, 2025.
\newblock \doi{10.18653/v1/2025.naacl-long.12}.

\bibitem[Chung et~al.(2025)Chung, Kerboua, Kardos, Solomatin, and
  Enevoldsen]{chung2025maintaining}
Isaac Chung, Imene Kerboua, Marton Kardos, Roman Solomatin, and Kenneth
  Enevoldsen.
\newblock Maintaining {MTEB}: Towards long term usability and reproducibility
  of embedding benchmarks.
\newblock \emph{arXiv preprint arXiv:2506.21182}, 2025.
\newblock \doi{10.48550/ARXIV.2506.21182}.

\bibitem[He et~al.(2022)He, Chen, Xie, Li, Doll{\'a}r, and
  Girshick]{he2022masked}
Kaiming He, Xinlei Chen, Saining Xie, Yanghao Li, Piotr Doll{\'a}r, and Ross
  Girshick.
\newblock Masked autoencoders are scalable vision learners.
\newblock In \emph{2022 IEEE/CVF Conference on Computer Vision and Pattern
  Recognition (CVPR)}, pages 15979--15988, 2022.
\newblock \doi{10.1109/CVPR52688.2022.01553}.

\bibitem[Godey et~al.(2024)Godey, de~la Clergerie, and
  Sagot]{godey2024anisotropy}
Nathan Godey, {\'E}ric de~la Clergerie, and Beno{\^\i}t Sagot.
\newblock Anisotropy is inherent to self-attention in transformers.
\newblock In \emph{Proceedings of the 18th Conference of the European Chapter
  of the Association for Computational Linguistics (Volume 1: Long Papers)},
  pages 35--48. Association for Computational Linguistics, 2024.
\newblock \doi{10.18653/v1/2024.eacl-long.3}.

\bibitem[Machina and Mercer(2024)]{machina2024anisotropy}
Anemily Machina and Robert Mercer.
\newblock Anisotropy is not inherent to transformers.
\newblock In \emph{Proceedings of the 2024 Conference of the North American
  Chapter of the Association for Computational Linguistics: Human Language
  Technologies (Volume 1: Long Papers)}, pages 4892--4907. Association for
  Computational Linguistics, 2024.
\newblock \doi{10.18653/v1/2024.naacl-long.274}.

\bibitem[Su et~al.(2021)Su, Cao, Liu, and Ou]{su2021whitening}
Jianlin Su, Jiarun Cao, Weijie Liu, and Yangyiwen Ou.
\newblock Whitening sentence representations for better semantics and faster
  retrieval.
\newblock \emph{arXiv preprint arXiv:2103.15316}, 2021.
\newblock \doi{10.48550/ARXIV.2103.15316}.

\bibitem[Ait-Saada and Nadif(2023)]{aitsaada2023anisotropy}
Mira Ait-Saada and Mohamed Nadif.
\newblock Is anisotropy truly harmful? {A} case study on text clustering.
\newblock In \emph{Proceedings of the 61st Annual Meeting of the Association
  for Computational Linguistics (Volume 2: Short Papers)}, pages 1194--1203.
  Association for Computational Linguistics, 2023.
\newblock \doi{10.18653/v1/2023.acl-short.103}.

\bibitem[Oyama et~al.(2023)Oyama, Yokoi, and Shimodaira]{oyama2023norm}
Momose Oyama, Sho Yokoi, and Hidetoshi Shimodaira.
\newblock Norm of word embedding encodes information gain.
\newblock In \emph{Proceedings of the 2023 Conference on Empirical Methods in
  Natural Language Processing}, pages 2108--2130, 2023.
\newblock \doi{10.18653/v1/2023.emnlp-main.131}.

\bibitem[Dehghani et~al.(2021)Dehghani, Tay, Gritsenko, Zhao, Houlsby, Diaz,
  Metzler, and Vinyals]{dehghani2021lottery}
Mostafa Dehghani, Yi~Tay, Alexey~A. Gritsenko, Zhe Zhao, Neil Houlsby, Fernando
  Diaz, Donald Metzler, and Oriol Vinyals.
\newblock The benchmark lottery.
\newblock \emph{arXiv preprint arXiv:2107.07002}, 2021.
\newblock \doi{10.48550/ARXIV.2107.07002}.

\bibitem[Ethayarajh and Jurafsky(2020)]{ethayarajh2020utility}
Kawin Ethayarajh and Dan Jurafsky.
\newblock Utility is in the eye of the user: A critique of {NLP} leaderboards.
\newblock In \emph{Proceedings of the 2020 Conference on Empirical Methods in
  Natural Language Processing (EMNLP)}, pages 4846--4853. Association for
  Computational Linguistics, 2020.
\newblock \doi{10.18653/v1/2020.emnlp-main.393}.

\bibitem[Bouthillier et~al.(2021)Bouthillier, Delaunay, Bronzi, Trofimov,
  Nichyporuk, Szeto, Sepah, Raff, Madan, Voleti, Kahou, Michalski, Serdyuk,
  Arbel, Pal, Varoquaux, and Vincent]{bouthillier2021accounting}
Xavier Bouthillier, Pierre Delaunay, Mirko Bronzi, Assya Trofimov, Brennan
  Nichyporuk, Justin Szeto, Naz Sepah, Edward Raff, Kanika Madan, Vikram
  Voleti, Samira~Ebrahimi Kahou, Vincent Michalski, Dmitriy Serdyuk, Tal Arbel,
  Chris Pal, Ga{\"e}l Varoquaux, and Pascal Vincent.
\newblock Accounting for variance in machine learning benchmarks.
\newblock In \emph{Proceedings of Machine Learning and Systems}, volume~3,
  pages 747--769, 2021.

\bibitem[Zhang and Hardt(2024)]{zhang2024tradeoffs}
Guanhua Zhang and Moritz Hardt.
\newblock Inherent trade-offs between diversity and stability in multi-task
  benchmarks.
\newblock In Ruslan Salakhutdinov, Zico Kolter, Katherine Heller, Adrian
  Weller, Nuria Oliver, Jonathan Scarlett, and Felix Berkenkamp, editors,
  \emph{Proceedings of the 41st International Conference on Machine Learning},
  volume 235 of \emph{Proceedings of Machine Learning Research}, pages
  58984--59002. PMLR, 21--27 Jul 2024.
\newblock URL \url{https://proceedings.mlr.press/v235/zhang24u.html}.

\bibitem[Hastie et~al.(2009)Hastie, Tibshirani, and
  Friedman]{hastie2009elements}
Trevor Hastie, Robert Tibshirani, and Jerome Friedman.
\newblock \emph{The Elements of Statistical Learning: Data Mining, Inference,
  and Prediction}.
\newblock Springer Series in Statistics. Springer, New York, 2nd edition, 2009.
\newblock \doi{10.1007/978-0-387-84858-7}.

\bibitem[Rosset et~al.(2003)Rosset, Zhu, and Hastie]{rosset2003margin}
Saharon Rosset, Ji~Zhu, and Trevor Hastie.
\newblock Margin maximizing loss functions.
\newblock In S.~Thrun, L.~Saul, and B.~Sch{\"o}lkopf, editors, \emph{Advances
  in Neural Information Processing Systems}, volume~16. MIT Press, 2003.
\newblock URL
  \url{https://proceedings.neurips.cc/paper_files/paper/2003/file/0fe473396242072e84af286632d3f0ff-Paper.pdf}.

\bibitem[Reimers and Gurevych(2019)]{reimers2019sentence}
Nils Reimers and Iryna Gurevych.
\newblock Sentence-{BERT}: Sentence embeddings using {S}iamese {BERT}-networks.
\newblock In \emph{Proceedings of the 2019 Conference on Empirical Methods in
  Natural Language Processing and the 9th International Joint Conference on
  Natural Language Processing (EMNLP-IJCNLP)}, pages 3982--3992, 2019.
\newblock \doi{10.18653/v1/D19-1410}.

\bibitem[Kendall(1945)]{kendall1945treatment}
M.~G. Kendall.
\newblock The treatment of ties in ranking problems.
\newblock \emph{Biometrika}, 33\penalty0 (3):\penalty0 239--251, 1945.
\newblock ISSN 1464-3510.
\newblock \doi{10.1093/biomet/33.3.239}.

\bibitem[Voorhees(1998)]{voorhees1998variations}
Ellen~M Voorhees.
\newblock Variations in relevance judgments and the measurement of retrieval
  effectiveness.
\newblock In \emph{Proceedings of the 21st annual international ACM SIGIR
  conference on Research and development in information retrieval}, pages
  315--323, 1998.

\bibitem[Daga and Ramu(2026)]{daga2026mtebprobescale_code}
Miit Daga and Swarna~Priya Ramu.
\newblock {mteb-probe-scale}: code for the study of vector length in {MTEB}
  classification [software], 2026.
\newblock URL \url{https://github.com/researchbackup27-sudo/mteb-probe-scale}.

\bibitem[{FlagOpen}(2024)]{flagembedding2024eval}
{FlagOpen}.
\newblock {C-MTEB} evaluation script \texttt{eval\_MTEB.py} (commit 49f1feb)
  [software], 2024.
\newblock URL
  \url{https://github.com/FlagOpen/FlagEmbedding/blob/49f1feb8862ba8d13043ae37a3102a44b7a48943/research/C_MTEB/eval_MTEB.py}.

\bibitem[{Microsoft}(2024)]{microsoft2024e5eval}
{Microsoft}.
\newblock {E5} evaluation script \texttt{mteb\_except\_retrieval\_eval.py}
  (commit 59d0483) [software], 2024.
\newblock URL
  \url{https://github.com/microsoft/unilm/blob/59d0483d235a338fcd57a1f90d4a199a39e0f401/e5/mteb_except_retrieval_eval.py}.

\end{thebibliography}

\end{document}